\documentclass{article}

\usepackage{xcolor}

\definecolor{linkblue}{RGB}{0,90,180}
\definecolor{lightlinkblue}{RGB}{0,90,180}

\usepackage[
    pdftex,
    colorlinks=true,
    bookmarksopen=true,
    linkcolor=lightlinkblue,
    citecolor=linkblue,      
    urlcolor=linkblue       
]{hyperref}
\usepackage{xspace}
\usepackage[
    a4paper,
    left=3cm,
    right=3cm,
    top=3cm,
    bottom=3cm
]{geometry}

\usepackage{booktabs}
\usepackage[T1]{fontenc}
\usepackage[utf8]{inputenc}
\usepackage{lmodern}
\usepackage{float}
\usepackage{bm}
\usepackage{lmodern}

\usepackage{libertine}
\usepackage{makecell}
\usepackage{bbm}
\usepackage{enumitem}
\usepackage{mathrsfs}
\usepackage{amssymb}
\usepackage{amsmath}
\usepackage{upgreek}
\usepackage{mathtools}
\usepackage{multirow,multicol}
\usepackage{amsthm}
\usepackage{comment}
\usepackage[font=small,labelfont=bf]{caption}
\usepackage{cleveref}
\theoremstyle{plain}
\newtheorem{theorem}{Theorem}[section]

\newtheorem{proposition}[theorem]{Proposition}
\newtheorem{lemma}[theorem]{Lemma}
\newtheorem{corollary}[theorem]{Corollary}

\newtheorem{remark}[theorem]{Remark}

\usepackage{graphicx} % Required for inserting images
\usepackage{quoting}
\usepackage{subcaption}
\usepackage[numbers,sort&compress]{natbib}

\newcommand{\vecsigma}{\bm{\sigma}}
\newcommand{\WB}{(\mathcal W,\mathcal B)}
\newcommand{\tnorm}[1]{\left\vert\!\left\vert\!\left\vert #1
\right\vert\!\right\vert\!\right\vert}

\usepackage{lineno}
\def\1{\mathbf{1}}

\renewcommand{\beta}{\upbeta}
\renewcommand{\eta}{\upeta}
 
\renewcommand{\leq}{\leqslant}
\renewcommand{\geq}{\geqslant}

\newcommand{\N}{\mathbb{N}}

\newcommand{\R}{\mathbb{R}}

\newcommand{\Z}{\mathbb{Z}}

\usepackage{xcolor}
\definecolor{gblue}{HTML}{418BC0}
\definecolor{gpink}{HTML}{F17EA7}
\definecolor{ggreen}{HTML}{BDE0D2}
\definecolor{gpeach}{HTML}{F3CCB7}

\usepackage{pifont}
\newif\ifredline
\ifdefined\cleanversion\redlinefalse\else\redlinetrue\fi
\ifredline
  
  \newenvironment{revblock}{\begingroup\color{red}}{\endgroup}
\else

\fi

\title{Quantitative Universal Approximation and Statistical Estimation with Narrow ReLU Networks}

\hypersetup{
  pdftitle={Quantitative Universal Approximation and Statistical Estimation with Narrow ReLU Networks},
  pdfauthor={Martin Hernandez and Enrique Zuazua},
  pdfkeywords={ReLU networks, Cartesian partitions, quantitative approximation, negative Sobolev norms, statistical estimation}
}

\author{
Martin Hernandez\textsuperscript{1,*} \qquad
Enrique Zuazua\textsuperscript{2,3,4}
}

\date{\vspace{-1cm}}

\begin{document}

\maketitle

\footnotetext[1]{
Department of Statistics and Data Science, University of California, Los Angeles, CA, USA
}

\footnotetext[2]{
Chair for Dynamics, Control, Machine Learning, and Numerics
(Alexander von Humboldt Professorship), Department of Mathematics,
Friedrich-Alexander-Universität Erlangen-Nürnberg,
91058 Erlangen, Germany.
}

\footnotetext[3]{
Departamento de Matemáticas, Universidad Autónoma de Madrid,
28049 Madrid, Spain.
}

\footnotetext[4]{
Chair of Computational Mathematics, Universidad de Deusto,
Av. de las Universidades 24, 48007 Bilbao, Basque Country, Spain.
}

\renewcommand{\thefootnote}{\fnsymbol{footnote}}
\footnotetext[1]{Corresponding author. Email: \texttt{martinh@ucla.edu}}
\renewcommand{\thefootnote}{\arabic{footnote}}

\begin{abstract}
We establish constructive and quantitative results for universal approximation and sample-based statistical estimation by deep ReLU networks of fixed width, with simultaneous control of the error, depth, and parameter magnitudes. On bounded domains, our construction yields universal approximation in $L^p$ for scalar- and vector-valued targets. For targets in $W^{1,p}$, networks of depth $\mathcal L$ achieve $L^p$ error of order $\mathcal L^{-1/d}$. For $1<p<\infty$ and $0<s\leq1$, we obtain $W^{-s,p}$ error of order $\mathcal L^{-s/d}$ for $L^p$ targets and $\mathcal L^{-(1+s)/d}$ for $W^{1,p}$ targets. For each approximation result, we provide explicit bounds for the $\ell^\infty$- and $\ell^2$-norms of the parameters. The corresponding networks have width $\max\{d+1,m+1\}$ for targets with values in $\R^m$. From $N$ noiseless samples drawn from a distribution with bounded density, we introduce a data-dependent neural network whose expected population risk for $\alpha$-H\"older targets is of order $N^{-2\alpha/(2\alpha+d)}$. Under uniform sampling, we improve this rate to order $(\log N/N)^{2\alpha/d}$, with depth of order $N/\log N$ and explicit parameter bounds. The results are based on a common geometric representation of cellwise-constant functions on Cartesian partitions. Numerical experiments using the explicit networks constructed in the proofs illustrate the predicted approximation, parameter-growth, and population-risk rates.
\end{abstract}
\setcounter{tocdepth}{1}
\tableofcontents
\vspace{0.5cm}

\section{Introduction}
\label{sec:introduction}
\subsection{Motivation}
\label{subsec:motivation}

Universal approximation theorems establish that neural networks are dense in broad classes of functions. The foundational results in \cite{Cybenko1989,Hornik1989MultilayerFN,LESHNO1993861} provide qualitative approximation statements for large classes of activation functions; see \cite{pinkus1999approximation,devore2021neural} for general accounts from the perspective of approximation theory. In its basic form, universal approximation asserts that for every target $f$ and every tolerance $\varepsilon>0$, there is a network $\Phi$ such that $\|f-\Phi\|\leq\varepsilon$ in the norm under consideration.

For quantitative approximation, the dependence of the network resources on $\varepsilon$ is essential. The relevant resources include width, depth, number of parameters, and parameter magnitudes. In a fixed-width architecture, the number of parameters is proportional to the depth, so a depth estimate also provides a size estimate. The magnitudes of the weights and biases contain additional information: a network may change between prescribed values across a region of small measure using relatively few parameters, while the required affine slopes become large. We therefore track both the largest coefficient and the aggregate Euclidean size of all parameters.

Much of the literature on qualitative and minimum-width universal approximation establishes the existence of a network with the required accuracy without providing, for a prescribed tolerance $\varepsilon$, an explicit network $\Phi_\varepsilon$. Such an existence statement does not by itself determine the required depth or the magnitude of the weights and biases. Quantitative approximation theory provides important complexity estimates, commonly in terms of the total number of neurons or parameters, but the simultaneous construction of a network with prescribed narrow width and explicit control of its approximation error, depth, and parameter norms is less developed. The deterministic problem addressed here is to obtain all these estimates for the same explicitly constructed network.

A related issue arises when the target function is available only through samples. Given independent noiseless observations $(X_i,f(X_i))_{i=1}^N$, a quantitative statistical result should identify a sample-dependent network, bound its expected population risk, and determine how its depth and parameter magnitudes depend on $N$. This requires an explicit rule that converts the observations into the weights and biases of the estimator, together with simultaneous statistical and architectural estimates.

In this paper, we address these deterministic and statistical problems from a constructive and quantitative perspective for deep ReLU networks of fixed narrow width.

\subsection{Contributions}
\label{subsec:contributions}
The paper has three main contributions.

\smallskip
\noindent\textbf{1) Explicit representation of Cartesian step functions.}
We show that every function that is constant on the cells of a finite Cartesian partition can be represented, away from a neighborhood of the cell boundaries of arbitrarily small measure, by a ReLU network of fixed narrow width. The required width is at most $\max\{d+1,m+1\}$ for functions defined in $\R^d$ with values in $\R^m$. The network is given explicitly, its depth grows linearly with the number of cells, and both parameter norms are estimated in terms of the partition geometry, the cell values, and the measure of the transition region. This representation result is the main ingredient in the approximation and statistical results in the paper.

\smallskip
\noindent\textbf{2) Quantitative approximation in strong and negative Sobolev norms.}
Using the representation result above, we establish universal approximation in $L^p$ for scalar- and vector-valued targets by networks of width at most $\max\{d+1,m+1\}$. Under $W^{1,p}$ regularity, an available depth budget $\mathcal L$ yields an $L^p$ approximation error of order $\mathcal L^{-1/d}$, together with explicit estimates for the $\ell^\infty$- and $\ell^2$-norms of the parameters. We also obtain quantitative approximation in $W^{-s,p}$. The error is of order $\mathcal L^{-s/d}$ for $L^p$ targets and $\mathcal L^{-(1+s)/d}$ for $W^{1,p}$ targets, with explicit parameter estimates in both cases.

\smallskip
\noindent\textbf{3) Statistical estimation from noiseless samples.}
From $N$ noiseless observations, we construct an explicit sample-dependent ReLU estimator of width at most $\max\{d+1,m+1\}$. For $\alpha$-H\"older targets and sampling distributions with bounded density, its expected population risk is of order $N^{-2\alpha/(2\alpha+d)}$, with explicit estimates for the required depth and both parameter norms. If the sampling density is also bounded below, a refined occupancy estimate yields the rate $(\log N/N)^{2\alpha/d}$ with depth of order $N/\log N$.
\smallbreak

Finally, numerical experiments using the explicit networks constructed illustrate the predicted approximation and population-risk rates, together with the corresponding growth of the parameter norms.

\subsection{Related work}
\label{subsec:related}

\textbf{Deep narrow networks and constructive approximation.}
The classical universal approximation theorems establish density in spaces of continuous or integrable functions \cite{Cybenko1989,Hornik1989MultilayerFN,LESHNO1993861,pinkus1999approximation}. Universal approximation under fixed-width constraints is studied in \cite{article2,hanin2017approximating,hanin2019universal,kidger2020universal}, and minimum-width thresholds for several approximation settings are obtained in \cite{park2020minimum,cai2022achieve,kim2024minimum}. Quantitative depth estimates near the minimal width are available for continuous targets in terms of their modulus of continuity \cite{hanin2017approximating,hanin2019universal}. Complementary architecture-conversion results approximate target networks by networks of width $O(d)$ and include variants with bounded weights or width at most $d+2$ \cite{vardi2022width}.

The compact-domain theorem in \cite{kim2024minimum} determines the exact minimum width $\max\{d_x,d_y,2\}$ for ReLU approximation. Its proof does not yield bounds on the network depth or parameter norms in terms of the prescribed approximation accuracy. Its proof relies on the existence of a finite subcover to select a finite family of half-spaces and on the existence of a separating projection. The finite-subcover argument does not control the number of selected half-spaces, while the separation argument does not control the magnitude of the projection coefficients. Therefore, the proof does not yield bounds on the network depth or parameter norms in terms of the prescribed approximation accuracy.

In \cite{park2020minimum}, a width-$(d+1)$ ReLU construction quantizes each input coordinate outside a small exceptional set and then maps the quantized inputs to prescribed scalar values. The final universal approximation result does not state explicit bounds for the total depth or parameter norms in terms of the prescribed approximation accuracy. In contrast, the present work treats arbitrary nonuniform Cartesian partitions and simultaneously records the dependence of the depth and both parameter norms on the partition geometry, the prescribed cell values, and the measure of the transition set. Explicit depth and parameter estimates for the finite-sample interpolation problem are developed in \cite{HZcontrol}.

The additional neuron in our construction stores the accumulating cell address while the $d$ input coordinates are processed. This explains the width $d+1$ and raises the question of whether comparable explicit depth and parameter bounds can be achieved at width $d$.

\smallbreak
\noindent
\textbf{Quantitative approximation and function spaces.}
Constructive approximation estimates for smooth or H\"older targets are obtained in \cite{yarotsky2017,shen2020neurons,lu2021smooth}, where complexity is measured through the number of weights or neurons or through width and depth; see also \cite{devore2021neural}. These works establish strong approximation rates, but they do not provide, for networks of fixed narrow width $\max\{d+1,m+1\}$ approximating $\R^m$-valued targets, simultaneous estimates of the required depth and of the $\ell^\infty$- and $\ell^2$-norms of all parameters. The present construction provides this simultaneous control for both scalar- and vector-valued targets.

Approximation of Sobolev targets with error measured in $W^{s,p}$ for $0\leq s\leq1$ is studied in \cite{guhring2020sobolev}. Sharp $L^p$-approximation rates for Sobolev and Besov classes are obtained in \cite{siegel}, while \cite{suzuki2019} combines Besov approximation with statistical estimation. Although \cite{siegel} considers networks of fixed width, the width is a sufficiently large dimension-dependent constant rather than the prescribed width $\max\{d+1,m+1\}$, and the analysis does not provide estimates for the $\ell^\infty$- and $\ell^2$-norms of the parameters. These works do not treat approximation in the negative Sobolev spaces $W^{-s,p}$ under the narrow-width regime considered here. In this regime, we obtain $W^{-s,p}$ error of order $\mathcal L^{-s/d}$ for $L^p$ targets and $\mathcal L^{-(1+s)/d}$ for $W^{1,p}$ targets, together with explicit parameter estimates.

The piecewise-constant approximation underlying our construction is connected with classical nonlinear and piecewise-constant approximation \cite{MR1689432,davydov2010algorithms}. Since ReLU is positively homogeneous, equivalent realizations may redistribute scale across adjacent layers. The estimated parameter norms therefore quantify the cost of the explicit realization constructed here.

\smallbreak
\noindent
\textbf{Statistical estimation and generalization.}
Risk bounds for neural-network estimators are commonly obtained by combining deterministic approximation with statistical complexity estimates for prescribed network classes \cite{schmidthieber2020,kohler2021,suzuki2019}. This literature includes nonasymptotic analyses that relate prediction risk to depth, width, sparsity, and network size \cite{schmidthieber2020,jiao2023deep}. Fixed-width architectures whose depth grows with the sample size are analyzed explicitly in \cite{jiao2023deep}. Histogram estimators and other local procedures provide direct data-dependent approximations with classical convergence guarantees over H\"older classes \cite{stone1982,gyorfi2002}, while regionwise approximation has been used to transfer nonparametric risk bounds to neural ODEs \cite{ALZneuralode}.

The work \cite{schneider2026nonlocal} studies deep-ReLU approximation of Sobolev and Barron functions when only function values are available, using nonlocal basis techniques. Their sampling results address different function classes and approximation mechanisms. Our result instead realizes a local histogram rule by the same prescribed-width Cartesian network used in the deterministic theory and tracks its depth and coefficient magnitudes.

Here the empirical cell averages are inserted directly into the Cartesian partition network, producing a ReLU estimator of width at most $\max\{d+1,m+1\}$. To the best of our knowledge, this is the first neural-histogram construction at this prescribed width for which an expected population-risk bound is accompanied by explicit estimates of the required depth and of both $\ell^2$ and $\ell^\infty$ norms. For noiseless observations of a H\"older target under a sampling distribution with bounded density, the analysis translates the sample size into mesh resolution, network depth, and parameter magnitudes. The resulting risk decomposition separates the contributions of within-cell approximation, empty cells, and the transition region.

\subsection{Organization}
\label{subsec:organization}
\Cref{sec:formulation} introduces the network architecture. \Cref{sec:main-results} presents the geometric representation of Cartesian partitions and its consequences for $L^p$ approximation, vector-valued targets, negative Sobolev norms, and statistical estimation from samples. \Cref{sec:numerical} presents numerical experiments illustrating the predicted approximation, parameter-growth, and population-risk rates. A discussion of the common mechanism, quantitative tradeoffs, and further directions follows in \Cref{sec:discussion}. The proofs are collected in \Cref{sec:proofs}.

\section{Problem formulation}
\label{sec:formulation}

\subsection{Network architecture and discrete-dynamical viewpoint}
\label{subsec:discrete_system}
Throughout, $\sigma:\R\to\R$ is the ReLU activation
$\sigma(s)=\max\{0,s\}$, and for $q\geq1$ we write $\vecsigma:\R^q\to\R^q$
for its componentwise action. Fix a depth $L\geq2$ and widths
$d_0,\ldots,d_L$ with $d_0=d$ and $d_L=m$. A ReLU multilayer perceptron is
defined by
\begin{align}\label{eq:dynamics}
 \begin{cases}
      x^{j}=\vecsigma\bigl(W_jx^{j-1}+b_j\bigr),
  \qquad j=1,\ldots,L-1,
  \qquad x^{0}=x,\\
  \Phi(x)=W_Lx^{L-1}+b_L.
 \end{cases}
\end{align}
Thus every hidden layer uses ReLU and the output layer is affine. Here
$W_j\in\R^{d_j\times d_{j-1}}$ and $b_j\in\R^{d_j}$. We collect the
parameters in $\mathcal W=(W_j)_{j=1}^{L}$ and
$\mathcal B=(b_j)_{j=1}^{L}$. The \emph{depth} of $\Phi$ is $L$ and its
\emph{width} is $w_{\max}=\max_{1\leq j<L}d_j$. We first consider scalar
outputs, corresponding to $m=1$; vector-valued outputs are treated in
\Cref{subsec:vector}. The recursion \eqref{eq:dynamics} can be read as a discrete dynamical system. The layer index plays the role of discrete time, $x^j$ is the evolving state, and $(W_j,b_j)$ determines the update performed at step $j$. When the hidden width is fixed, increasing the depth increases the number of successive nonlinear transformations available to the network. In this sense, width determines the dimension of the state carried across the hidden layers, while depth determines the number of sequential updates.

\smallbreak
\noindent
\textbf{Parameter norms.} We measure the size of the parameters through
\begin{align}\label{eq:param_norms}
  \tnorm{\WB}_2
  :=\Bigl(\textstyle\sum_{j=1}^{L}
  \|W_j\|_F^2+\|b_j\|_2^2\Bigr)^{1/2},
  \qquad
  \tnorm{\WB}_\infty
  :=\max_{1\leq j\leq L}
  \bigl\{\|W_j\|_\infty,\|b_j\|_\infty\bigr\},
\end{align}
where $\|\cdot\|_F$ is the Frobenius norm and $\|\cdot\|_\infty$ the
entrywise maximum. The norms in \eqref{eq:param_norms} follow \cite{HZcontrol}, where they are employed to quantify the cost of controllability for finite ensembles.

The two norms capture complementary aspects of this dynamics. The quantity $\tnorm{\WB}_\infty$ controls the largest scalar coefficient and therefore records the steepness required to create narrow transition regions. The quantity $\tnorm{\WB}_2$ measures the aggregate Euclidean size of all weights and biases. If the hidden widths are bounded by $w$ and the depth is $L$, the number of scalar parameters is at most $C_{d,m,w}L$, and hence $\tnorm{\WB}_2\leq C_{d,m,w}L^{1/2}\tnorm{\WB}_\infty$. For the fixed narrow widths used below, this constant depends only on $d$ and $m$. Thus the depth measures the number of sequential operations, while the two norms quantify their largest and cumulative amplitudes.

\medbreak
The universal approximation problem, which is a deterministic approximation problem, seeks a network of fixed width that achieves a given accuracy in a prescribed norm. We quantify how the required depth and the two parameter norms depend on the error tolerance and the regularity of the target. We then consider a statistical-estimation problem in which the target is observed through samples, the network is evaluated by its expected population risk, and its depth and parameter norms are estimated in terms of the sample size.

\smallbreak

The principal rates and parameter-norm bounds are summarized in \Cref{tab:rates_overview}; their precise assumptions are stated in the corresponding theorems. The $\ell^\infty$- and $\ell^2$-norms refer to $\tnorm{\WB}_\infty$ and $\tnorm{\WB}_2$, respectively. In the last two columns, the $O(\cdot)$ notation suppresses constants and the norms of the fixed target; the exponents $\kappa_{d,p}$, $\lambda_0$, and $\lambda_1$ are defined in \eqref{eq:lp_parameter_exponent} and \eqref{eq:negative_parameter_exponents}.

\begin{table}[ht]
\centering
\footnotesize
\setlength{\tabcolsep}{4pt}
\renewcommand{\arraystretch}{1.28}
\begin{tabular}{@{}p{0.22\linewidth}p{0.16\linewidth}p{0.14\linewidth}p{0.20\linewidth}p{0.20\linewidth}@{}}
\hline
Setting & Error criterion & Error rate & $\ell^\infty$-norm & $\ell^2$-norm \\
\hline
$f\in W^{1,p}$
& $L^p$ error
& $\mathcal L^{-1/d}$
& $O(\mathcal L^{\kappa_{d,p}})$
& $O(\mathcal L^{\kappa_{d,p}+1/(2d)})$ \\
$f\in L^p$
& $W^{-s,p}$ error
& $\mathcal L^{-s/d}$
& $O(\mathcal L^{1+\lambda_0/d})$
& $O(\mathcal L^{1+\lambda_0/d+1/(2d)})$ \\
$f\in W^{1,p}$
& $W^{-s,p}$ error
& $\mathcal L^{-(1+s)/d}$
& $O(\mathcal L^{1+\lambda_1/d})$
& $O(\mathcal L^{1+\lambda_1/d+1/(2d)})$ \\
$N$ samples, bounded-density $\mu$, $f\in C^{0,\alpha}$
& Expected population risk
& $N^{-2\alpha/(2\alpha+d)}$
& $O(N)$
& $O\!\left(N^{1+\frac{1}{2(2\alpha+d)}}\right)$ \\

$N$ samples, $\mu$ with density bounded above and below, $f\in C^{0,\alpha}$
& Expected population risk
& $\left(\dfrac{\log N}{N}\right)^{2\alpha/d}$
& $O\!\left(\left(\dfrac{N}{\log N}\right)^{1+\frac{2\alpha}{d}}\right)$
& $O\!\left(\left(\dfrac{N}{\log N}\right)^{1+\frac{2\alpha}{d}+\frac{1}{2d}}\right)$ \\
\hline
\end{tabular}
\caption{Overview of the quantitative estimates. Here $\mathcal L$ denotes the network depth and $N$ the sample size.}
\label{tab:rates_overview}
\end{table}

\section{Main results}
\label{sec:main-results}

The results in this section are organized around the geometric representation principle established first. This principle converts cellwise-constant approximants into narrow ReLU networks with explicit estimates for their depth and parameter norms. It is the common constructive ingredient in both the deterministic approximation theorems and the statistical result. Throughout this section, $L$ denotes the depth of a particular network, whereas $\mathcal L$ denotes an available depth budget in the quantitative approximation results.

\subsection{The geometric core: representation of Cartesian partitions}
\label{subsec:geometric_core}

\begin{figure}[ht]
\centering
\includegraphics[width=0.9\linewidth]{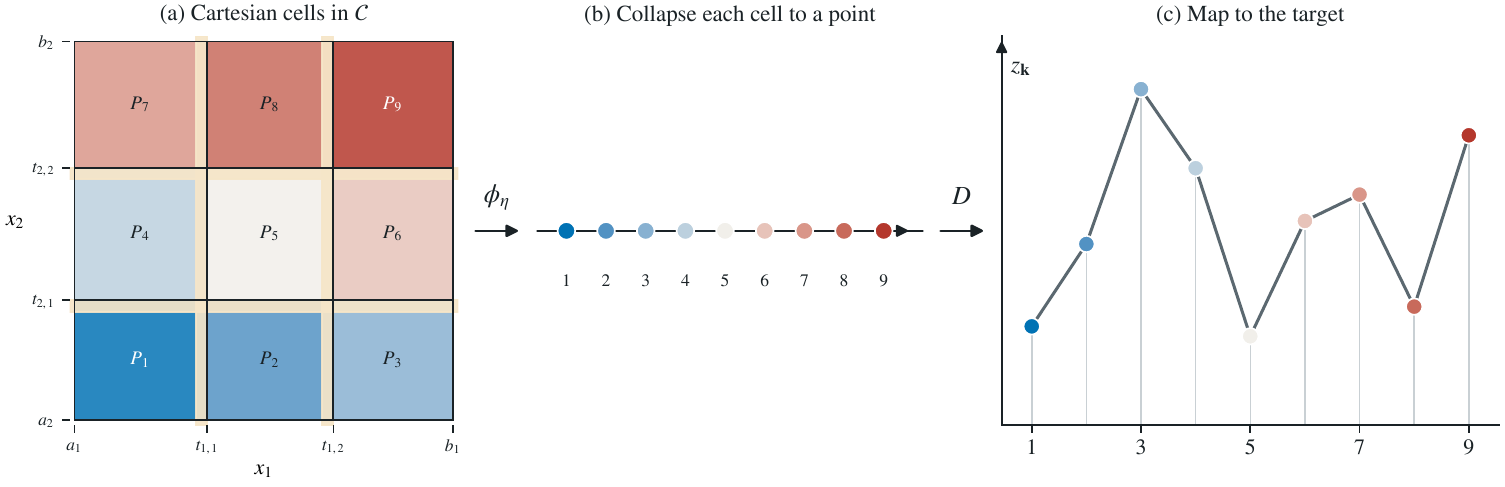}
\caption{The two-step construction of Proposition \ref{prop:partition} in dimension $d=2$. Panel (a) shows the Cartesian cells $P_1,\ldots,P_9$. Away from the transition set, the geometric map $\phi_\eta$ collapses each cell to a distinct scalar address, as illustrated in panel (b). The
one-dimensional piecewise-affine map $D$ then sends these addresses to the
prescribed values, as shown in panel (c). Thus the full network is
$\Phi_\eta=D\circ\phi_\eta$.}
\label{fig:collapse0}
\end{figure}

We begin by considering scalar values prescribed on the cells of a finite Cartesian partition. Let $\mathcal C=\prod_{r=1}^{d}[a_r,b_r]$ be an axis-aligned rectangle. For every $r\in\{1,\ldots,d\}$, let $H_r:=b_r-a_r$ and $n_r\geq1$, and fix a partition
\begin{align}\label{eq:coord_partition}
  a_r=t_{r,0}<t_{r,1}<\cdots<t_{r,n_r}=b_r,
  \qquad r=1,\ldots,d.
\end{align}
Define $\mathcal I:=\prod_{r=1}^{d}\{0,\ldots,n_r-1\}$ and the mixed-radix coefficients $c_1:=1$ and $c_r:=\prod_{j=1}^{r-1}n_j$ for $2\leq r\leq d$. For $\boldsymbol k=(k_1,\ldots,k_d)\in\mathcal I$, let
\begin{align}\label{eq:cells}
  P_{\boldsymbol k}
  :=\prod_{r=1}^{d}[t_{r,k_r},t_{r,k_r+1}].
\end{align}
Shared boundaries are assigned according to a fixed half-open convention, with the outer boundary of $\mathcal C$ included in the corresponding terminal cells. With this convention, the resulting $K:=\prod_{r=1}^{d}n_r$ cells form a measurable partition of $\mathcal C$; see \Cref{fig:collapse0}. To quantify the dependence of the network parameters on the partition, introduce the smallest cell width and the total density of coordinate interfaces,
\begin{align}\label{eq:geom_quantities}
  \underline h
  :=\min_{1\leq r\leq d}\ \min_{0\leq j<n_r}
  (t_{r,j+1}-t_{r,j}),
  \qquad
  \Gamma:=\sum_{r=1}^{d}\frac{n_r-1}{H_r},
\end{align}
respectively. After relabelling the coordinates if necessary, we assume without loss of generality that $n_d=\max_{1\leq r\leq d}n_r$. The next result shows that a width-$(d+1)$ ReLU MLP attains any prescribed value on each cell, outside a set of arbitrarily small measure, with explicit estimates of its depth and parameter norms.

\begin{proposition}[Cellwise representation of a Cartesian partition]
\label{prop:partition}
Let $R\geq0$ and let $z_{\boldsymbol k}\in[-R,R]$ be prescribed for every $\boldsymbol k\in\mathcal I$. Then, for every $\eta\in(0,|\mathcal C|)$, there exist a measurable set $E_\eta\subset\mathcal C$ with $|E_\eta|<\eta$ and a ReLU network $\Phi_\eta:\R^d\to\R$ of width $d+1$ and depth $\mathcal L_\eta\leq3K+d$ such that
\begin{align}\label{eq:prop_exact}
  \Phi_\eta(x)=z_{\boldsymbol k}
  \quad\text{for all }x\in P_{\boldsymbol k}\setminus E_\eta,
  \qquad\text{and}\qquad
  |\Phi_\eta|\leq R\ \text{ on }\mathcal C.
\end{align}
Moreover, its parameters satisfy
\begin{align}\label{eq:prop_param_infty}
  \tnorm{\WB}_\infty
  \leq C_{\mathcal C,d}
  \left[
    1+RK
    +\frac{K}{n_d}
    \left(\underline h^{-1}
    +\frac{|\mathcal C|\Gamma}{\eta}\right)
  \right]
\end{align}
and
\begin{align}\label{eq:prop_param_two}
  \tnorm{\WB}_2
  \leq C_{\mathcal C,d}
  \left[
  (K+d)^{1/2}+RK+
  \left(\sum_{r=1}^d(n_r-1)c_r^2\right)^{1/2}
  \left(\underline h^{-1}+\frac{|\mathcal C|\Gamma}{\eta}\right)
  \right].
\end{align}
\end{proposition}

\begin{remark}[Separation of geometry and values]
\label{rem:geometry}
The construction in Proposition \ref{prop:partition} separates two independent tasks. The map $\phi_\eta$ depends only on the Cartesian partition and on $\eta$; it assigns the address $\ell(\boldsymbol k)$ to $P_{\boldsymbol k}\setminus E_\eta$. The one-dimensional map $D$ contains all dependence on the prescribed values, through $D(\ell(\boldsymbol k))=z_{\boldsymbol k}$. This separation is reused without changing the geometric map for vector-valued outputs and for the random cell values in \Cref{thm:histogram}. The parameter cost of shrinking the transition region is explicit in \eqref{eq:prop_param_infty}: a smaller $\eta$ improves the exceptional-set error but requires larger weights.
\end{remark}

\begin{remark}[Exact representation of simple functions]
\label{rem:step_functions}
For a measurable set $A\subset\R^d$, let $\mathbf 1_A:\R^d\to\{0,1\}$ denote its indicator function. Assign the shared cell boundaries according to a fixed half-open convention and define the Cartesian step function $g:=\sum_{\boldsymbol k\in\mathcal I}z_{\boldsymbol k}\mathbf 1_{P_{\boldsymbol k}}$. Then Proposition \ref{prop:partition} gives $\Phi_\eta=g$ on $\mathcal C\setminus E_\eta$. Here $E_\eta$ is the transition set of the construction and informally corresponds to the cream-colored regions between adjacent cells in \Cref{fig:collapse0}; see \eqref{eq:definition_E_eta} for its formal definition. Moreover, $|E_\eta|<\eta$. Thus, the network reproduces $g$ exactly away from $E_\eta$. In general, some transition region is unavoidable: whenever adjacent cells carry different values, $g$ is discontinuous across their common interface, whereas every ReLU network is continuous. Consequently, global exact reproduction is generally impossible, but the region on which the transition occurs can be made arbitrarily small.
\end{remark}

\subsection{Approximation in \texorpdfstring{$L^p$}{Lp}}
\label{subsec:lp}
Approximation in $L^p$ provides a natural first application of the cellwise representation developed above. It applies to arbitrary integrable targets and measures the error across the entire domain. The next theorem first establishes universal approximation on bounded domains using networks of width $d+1$. Under $W^{1,p}$ regularity, it also quantifies the depth required to achieve a prescribed accuracy and gives explicit bounds for both parameter norms.

Fix $\delta\in(0,1/2]$ and set
\begin{equation}\label{eq:lp_parameter_exponent}
\kappa_{d,p}:=
\begin{cases}
2,&p<d,\\
2+\delta,&p=d>1,\\
1+p/d,&p>d\ \text{or}\ d=p=1.
\end{cases}
\end{equation}
In the case $p=d>1$, the constants in the following $L^p$ approximation estimates may also depend on $\delta$.

\begin{theorem}[Geometric universal approximation in $L^p$]
\label{thm:lp}
Let $1\leq p<\infty$, $d\geq1$, and let $\Omega\subset\R^d$ be a bounded
domain. For every $f\in L^p(\Omega)$ and every $\varepsilon>0$ there is
a ReLU network $\Phi_\varepsilon$ of width $d+1$ with
\begin{align}\label{eq:lp_qualitative}
  \|\Phi_\varepsilon-f\|_{L^p(\Omega)}<\varepsilon.
\end{align}
If, in addition, $\Omega$ is a bounded Lipschitz domain and
$f\in W^{1,p}(\Omega)$, then there are constants
$C_{\Omega,d,p}>0$ and $L_0=L_0(d)\geq1$ such that for every integer
$\mathcal L\geq L_0$ one can choose a network $\Phi_{\mathcal L}$ of width
$d+1$ and depth at most $\mathcal L$ with
\begin{align}\label{eq:lp_rate}
  \|\Phi_{\mathcal L}-f\|_{L^p(\Omega)}
  \leq C_{\Omega,d,p}\,\|f\|_{W^{1,p}(\Omega)}\,\mathcal L^{-1/d},
\end{align}
whose parameters obey
\begin{align}\label{eq:lp_param}
  \tnorm{\WB}_\infty
  \leq C_{\Omega,d,p}
  \bigl(1+\|f\|_{W^{1,p}(\Omega)}\bigr)
  \mathcal L^{\kappa_{d,p}},
  \qquad
  \tnorm{\WB}_2
  \leq C_{\Omega,d,p}
  \bigl(1+\|f\|_{W^{1,p}(\Omega)}\bigr)
  \mathcal L^{\kappa_{d,p}+1/(2d)} .
\end{align}
Equivalently, an $L^p$ error below $\varepsilon$ is reached with depth $\mathcal L\leq C_{\Omega,d,p}\bigl(1+\|f\|_{W^{1,p}(\Omega)}^{d}
\varepsilon^{-d}\bigr)$.
\end{theorem}

\begin{remark}[Near-optimality among networks with encodable coefficients]
\label{rem:encodable}
Certain approximation schemes for fixed-width ReLU networks use bit extraction to achieve rates of order $\mathcal L^{-2/d}$ as the depth $\mathcal L$ increases \cite{siegel}, by storing a large amount of information in individual real-valued coefficients. A natural restriction is to require every coefficient in $(\mathcal{W},\mathcal B)$ to belong to a target-independent finite set $V_{\mathcal L}$ satisfying $\#V_{\mathcal L}\leq\mathcal L^\kappa$ for some fixed $\kappa\geq1$.

For the unit ball $\mathcal U$ of $W^{1,p}(\Omega)$, \Cref{prop:encodable} shows that any fixed-width family satisfying this restriction has worst-case $L^p$ error at least of order $(\mathcal L\log\mathcal L)^{-1/d}$. Conversely, the explicit networks constructed in \Cref{thm:lp} can be quantized so that all their coefficients belong to a target-independent set $V_{\mathcal L}$ satisfying $\#V_{\mathcal L}\leq\mathcal L^{\kappa_0}$ for some fixed $\kappa_0$, while preserving the rate $\mathcal L^{-1/d}$ and the parameter estimates in \eqref{eq:lp_param}. Consequently, the rate in \eqref{eq:lp_rate} is optimal up to the factor $(\log\mathcal L)^{1/d}$ among fixed-width networks with polynomially many admissible values per coefficient. The lower bound follows the rate-distortion viewpoint of \cite{BGKP2019,EPGB2021}. A fixed-width network of depth $\mathcal L$ has $O(\mathcal L)$ coefficients, and the restriction $\#V_{\mathcal L}\leq\mathcal L^\kappa$ leaves at most $\mathcal L^{C\mathcal L}$ admissible parameter assignments. Comparing this number with the metric entropy of the unit ball of $W^{1,p}(\Omega)$ gives the stated lower bound. The complete statement and proof are given in \Cref{prop:encodable}.
\end{remark}

\begin{remark}[Proof strategy and origin of the depth rate]
\label{rem:twostep}
For the qualitative statement, the target is approximated in $L^p$ by a Cartesian step function, and Proposition \ref{prop:partition} represents its cell values outside a transition set whose measure is chosen sufficiently small. For the quantitative statement, the target is extended to a surrounding rectangle and its averages are prescribed on a uniform mesh with $n$ cells in each coordinate. The cellwise Poincar\'e inequality gives an error of order $n^{-1}$. The transition measure is chosen using the Sobolev integrability of the target so that the network representation contributes the same order. Since the mesh contains $n^d$ cells and the depth is of order $n^d$, the relation $n^{-1}\asymp\mathcal L^{-1/d}$ yields \eqref{eq:lp_rate}. The parameter estimates follow from the uniform-mesh specialization of Proposition \ref{prop:partition}.
\end{remark}

\subsection{Vector-valued approximation}
\label{subsec:vector}
The geometric collapse is independent of the output dimension. The
one-dimensional value map is widened to carry the $m$ prescribed
components simultaneously over the same scalar addresses. This yields the
vector-valued counterpart of \Cref{thm:lp} with no change to the geometric
part.

\begin{corollary}[Vector-valued geometric approximation]
\label{cor:vector}
Let $1\leq p<\infty$, $d,m\geq1$, and let $\Omega\subset\R^d$ be a bounded
domain. For every $f\in L^p(\Omega;\R^{m})$ and every $\varepsilon>0$
there is a ReLU network $\Phi_\varepsilon:\R^d\to\R^{m}$ of width
$w_{\max}=\max\{d+1,m+1\}$ with
$\|\Phi_\varepsilon-f\|_{L^p(\Omega;\R^m)}<\varepsilon$. If, moreover,
$\Omega$ is a bounded Lipschitz domain and $f\in W^{1,p}(\Omega;\R^{m})$,
then there exists $L_0=L_0(d)\geq1$ such that for every integer
$\mathcal L\geq L_0$ there is a network $\Phi_{\mathcal L}$ of that width and depth at most $\mathcal L$ with \begin{align}\label{eq:vector_rate}
  \|\Phi_{\mathcal L}-f\|_{L^p(\Omega;\R^m)}
  \leq C_{\Omega,d,m,p}\,\|f\|_{W^{1,p}(\Omega;\R^m)}\,
  \mathcal L^{-1/d},
\end{align}
and with the same parameter bounds as in \eqref{eq:lp_param}, with
$\|f\|_{W^{1,p}(\Omega)}$ replaced by $\|f\|_{W^{1,p}(\Omega;\R^m)}$ and
$C_{\Omega,d,p}$ by $C_{\Omega,d,m,p}$.
\end{corollary}

\subsection{Approximation in negative Sobolev norms}
\label{subsec:negative_sobolev}

Approximation in strong norms measures the local magnitude of the error directly. In many problems, however, accuracy is naturally understood in a weaker sense, through the action of the error on regular test functions, as occurs in weak formulations of partial differential equations and in distributional convergence. Negative Sobolev norms formalize this perspective. They are particularly well suited to the present construction because replacing a function by its cell averages preserves its mean on every cell. The resulting local discrepancies compensate when tested against slowly varying functions, leading to improved depth--error estimates without changing the network architecture.

\smallskip
For $1<p<\infty$, let $p':=p/(p-1)$ and fix $0<s\leq1$. We use the zero-extension space
\begin{equation*}
W_0^{s,p'}(\Omega;\R^m)
:=
\left\{
\psi\in W^{s,p'}(\Omega;\R^m):
\widetilde\psi\in W^{s,p'}(\R^d;\R^m)
\right\},
\end{equation*}
endowed with the norm $\|\psi\|_{W_0^{s,p'}(\Omega;\R^m)}
:=
\|\widetilde\psi\|_{W^{s,p'}(\R^d;\R^m)},$ where $\widetilde\psi$ denotes extension by zero; see \cite{dpv2012} for background on fractional Sobolev spaces. We define
\begin{equation*}
W^{-s,p}(\Omega;\R^m)
:=
\bigl(W_0^{s,p'}(\Omega;\R^m)\bigr)^*,
\end{equation*}
with duality pairing induced by the Euclidean inner product on $\R^m$. Thus, for $u\in L^p(\Omega;\R^m)$,
\begin{equation}\label{eq:negative_norm_definition}
\|u\|_{W^{-s,p}(\Omega;\R^m)}
=
\sup_{\substack{\psi\in W_0^{s,p'}(\Omega;\R^m)\\
\|\psi\|_{W_0^{s,p'}(\Omega;\R^m)}\leq1}}
\left|
\int_\Omega u(x)\cdot\psi(x)\,dx
\right|.
\end{equation}
To state the parameter estimates, we introduce the Sobolev exponents used to control the cell averages and the contribution of the transition set. Define
\begin{equation}\label{eq:negative_support_exponents}
q_{d,p}:=
\begin{cases}
dp/(d-p),&p<d,\\
2p,&p=d>1,\\
\infty,&p>d\ \text{or}\ d=p=1,
\end{cases}
\quad
q^*_{d,p,s}:=
\begin{cases}
dp'/(d-sp'),&sp'<d,\\
2p',&sp'=d,\\
\infty,&sp'>d,
\end{cases}
\end{equation}
and $\beta_{d,p,s}:=1-\frac{1}{q^*_{d,p,s}}$, with $1/\infty:=0$. Finally, set
\begin{equation}\label{eq:negative_parameter_exponents}
\lambda_0:=\frac{s+d/p}{\beta_{d,p,s}},
\qquad
\lambda_1:=\frac{1+s+d/q_{d,p}}{\beta_{d,p,s}}.
\end{equation}

\begin{theorem}[Geometric approximation in negative Sobolev norms]
\label{thm:negative_sobolev_approximation}
Let $1<p<\infty$, $0<s\leq1$, $m\geq1$, and let $\Omega\subset\R^d$ be a bounded Lipschitz domain. There exists $L_0=L_0(d)$ such that, for every integer $\mathcal L\geq L_0$, the following statements hold with networks of width at most $\max\{d+1,m+1\}$ and depth at most $\mathcal L$.
\begin{enumerate}
\item If $f\in L^p(\Omega;\R^m)$, there exists a ReLU network $\Phi_{\mathcal L}:\R^d\to\R^m$ such that
\begin{equation}\label{eq:negative_lp_rate}
\|\Phi_{\mathcal L}-f\|_{W^{-s,p}(\Omega;\R^m)}
\leq
C_{\Omega,d,m,p,s}
\|f\|_{L^p(\Omega;\R^m)}
\mathcal L^{-s/d}.
\end{equation}
Its parameters satisfy
\begin{equation}\label{eq:negative_lp_parameters}
  \tnorm{\WB}_\infty
  \leq C_{\Omega,d,m,p,s}
  \bigl(1+\|f\|_{L^p(\Omega;\R^m)}\bigr)
  \mathcal L^{1+\lambda_0/d}
\end{equation}
and
\begin{equation}\label{eq:negative_lp_parameters_two}
  \tnorm{\WB}_2
  \leq C_{\Omega,d,m,p,s}
  \bigl(1+\|f\|_{L^p(\Omega;\R^m)}\bigr)
  \mathcal L^{1+\lambda_0/d+1/(2d)}.
\end{equation}
\item If $f\in W^{1,p}(\Omega;\R^m)$, there exists a ReLU network $\widetilde\Phi_{\mathcal L}:\R^d\to\R^m$ such that
\begin{equation}\label{eq:negative_w1p_rate}
\|\widetilde\Phi_{\mathcal L}-f\|_{W^{-s,p}(\Omega;\R^m)}
\leq
C_{\Omega,d,m,p,s}
\|f\|_{W^{1,p}(\Omega;\R^m)}
\mathcal L^{-(1+s)/d}.
\end{equation}
Its parameters satisfy
\begin{equation}\label{eq:negative_w1p_parameters}
  \tnorm{\WB}_\infty
  \leq C_{\Omega,d,m,p,s}
  \bigl(1+\|f\|_{W^{1,p}(\Omega;\R^m)}\bigr)
  \mathcal L^{1+\lambda_1/d}
\end{equation}
and
\begin{equation}\label{eq:negative_w1p_parameters_two}
\tnorm{\WB}_2
\leq C_{\Omega,d,m,p,s}
\bigl(1+\|f\|_{W^{1,p}(\Omega;\R^m)}\bigr)
\mathcal L^{1+\lambda_1/d+1/(2d)}.
\end{equation}
\end{enumerate}
\end{theorem}

\begin{remark}[Cellwise cancellation and the negative-norm gain]
\label{rem:negative_sobolev_gain}
For $W^{1,p}$ targets, measuring the error in a negative Sobolev norm improves the depth rate obtained for the strong $L^p$ error. The underlying mechanism is a local zero-mean identity. For a cell $P$, let $f_P$ and $\psi_P$ denote the averages of $f$ and a test function $\psi$ over $P$. Since $\int_P(f-f_P)\,dx=0$, one has
\begin{equation*}
\int_P(f-f_P)\cdot\psi\,dx
=
\int_P(f-f_P)\cdot(\psi-\psi_P)\,dx.
\end{equation*}
We refer to this identity as \emph{cellwise cancellation} in the proof. It shows that the constant part of the test function makes no contribution to the duality pairing. The fractional Poincar\'e--Wirtinger inequality then contributes a factor $n^{-s}$. If $f\in W^{1,p}$, the classical Poincar\'e--Wirtinger inequality supplies the additional factor $n^{-1}$ for the cell-average approximation. Since $n\asymp\mathcal L^{1/d}$, this improves the strong-norm rate $\mathcal L^{-1/d}$ to $\mathcal L^{-(1+s)/d}$; for an $L^p$ target, cancellation alone gives $\mathcal L^{-s/d}$.

The exponents in the parameter estimates arise from balancing this approximation error with the error on the transition set. The embedding $W_0^{s,p'}\hookrightarrow L^{q^*_{d,p,s}}$ bounds the negative norm of a bounded function supported on $E_\eta$ by its amplitude times $|E_\eta|^{\beta_{d,p,s}}$. The cell-average amplitudes grow at most like $n^{d/p}$ for $L^p$ targets and $n^{d/q_{d,p}}$ for $W^{1,p}$ targets. Choosing $\eta$ so that the transition contribution has order $n^{-s}$ or $n^{-(1+s)}$ gives the exponents $\lambda_0$ and $\lambda_1$ in \eqref{eq:negative_parameter_exponents}. The corresponding parameter powers then record the cost $\eta^{-1}$ of producing these increasingly narrow transitions.
\end{remark}

\subsection{Statistical estimation from samples via neural histograms}
\label{subsec:histogram}

Let $X_1,\ldots,X_N$ be independent samples from a known probability measure $\mu$ on $\mathcal C$ with density
$q_\mu\in L^\infty(\mathcal C)$ with respect to Lebesgue measure, and set $\overline q:=\|q_\mu\|_{L^\infty(\mathcal C)}.$ Suppose that the available information is the noiseless data
$(X_i,f(X_i))_{i=1}^N$, and write
$S_N:=(X_1,\ldots,X_N)$ for the training sample. The network
$\widehat\Phi_{N}$ is constructed directly from these $N$ observations. For a
new input $X\sim\mu$, independent of $S_N$, its conditional population risk is
$\mathbb E_{X\sim\mu}[\|\widehat\Phi_{N}(X)-f(X)\|_2^2]
=\|\widehat\Phi_N-f\|_{L^2(\mu;\R^m)}^2$. The expectation in the theorem below then averages this population risk over the training sample $S_N$ of size $N$.

\begin{figure}[H]
\centering
\includegraphics[width=0.94\linewidth]{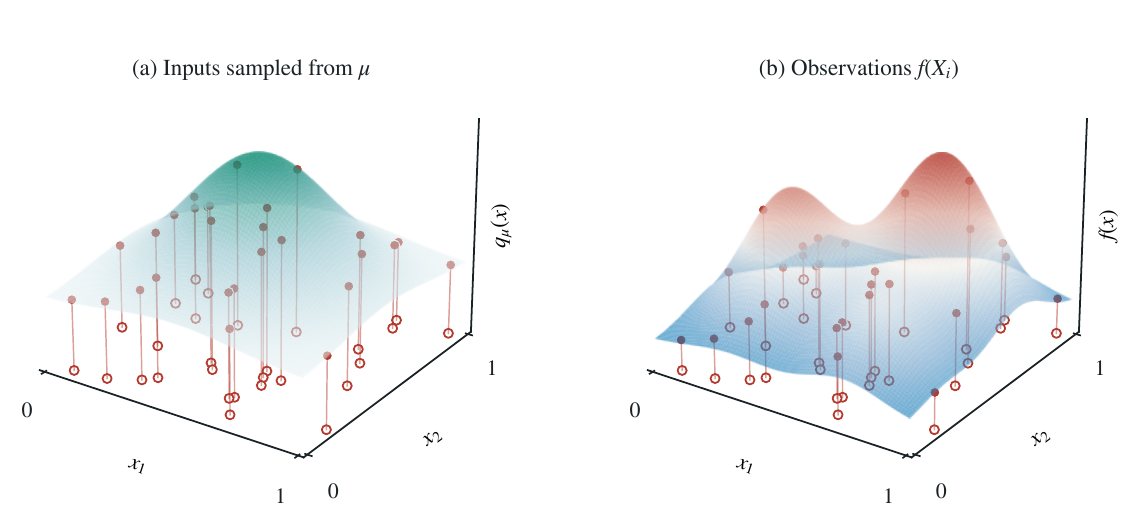}
\caption{Sampling and noiseless observation model in dimension $d=2$. Panel (a) shows the density $q_\mu$ and inputs $X_i$ sampled from $\mu$; the vertical segments connect the sample locations on $\mathcal C$ to the values $q_\mu(X_i)$. Panel (b) shows the target $f$ and lifts the same inputs to the observed values $f(X_i)$. Open circles identify the sample locations in $\mathcal C$.}
\label{fig:sampling_observations}
\end{figure}

We divide each side of $\mathcal C$ into $n\geq2$ equal parts. The sampling model and the observed values are illustrated in \Cref{fig:sampling_observations}.
The following theorem quantifies the population risk and the network size of the resulting estimator.

\begin{theorem}[Population risk of a neural histogram]
\label{thm:histogram}
Let $N\geq1$, $0<\alpha\leq1$, $m\geq1$, and let
$f\in C^{0,\alpha}(\mathcal C;\R^m)$. Set $R:=\|f\|_{L^\infty(\mathcal C;\R^m)}$ and
$A:=[f]_{C^{0,\alpha}(\mathcal C;\R^m)}:=\sup_{x,y\in\mathcal C,\,x\neq y}\|f(x)-f(y)\|_2/|x-y|^\alpha$. For every $n\geq2$ and every $\eta\in(0,|\mathcal C|)$, there is a
sample-dependent ReLU network
$\widehat\Phi_{N,n,\eta}:\R^d\to\R^m$ of width at most
$\max\{d+1,m+1\}$ and depth at most $3n^d+d$ such that
\begin{align}\label{eq:hist_risk}
  \mathbb E\!\left[
    \|\widehat\Phi_{N,n,\eta}-f\|_{L^2(\mu;\R^m)}^2
  \right]
  \leq C_{\mathcal C,d,m}
  \left[
    A^2n^{-2\alpha}
    +\frac{R^2n^d}{N+1}
    +R^2\overline q\,\eta
  \right].
\end{align}
For every sample, its parameters satisfy $\tnorm{\WB}_\infty
  \leq C_{\mathcal C,d,m}
  \left[
    1+(1+R)n^d+n^d\eta^{-1}
  \right]$ and
  \[
  \tnorm{\WB}_2
  \leq C_{\mathcal C,d,m}
  \left[n^{d/2}+Rn^d+n^{d+1/2}(1+\eta^{-1})\right].
  \]
In particular, with
\begin{align}\label{eq:hist_scales}
  n_N
  &:=\max\bigl\{2,\lceil N^{1/(2\alpha+d)}\rceil\bigr\},
  &
  \eta_N
  &:=c_{\mathcal C}n_N^{-2\alpha},
  &
  c_{\mathcal C}
  &:=\min\{1,|\mathcal C|/2\},
\end{align}
one obtains
\begin{align}\label{eq:hist_rate}
  \mathbb E\!\left[
    \|\widehat\Phi_{N,n_N,\eta_N}-f\|_{L^2(\mu;\R^m)}^2
  \right]
  \leq C_{\mathcal C,d,m,\alpha}
  \bigl[A^2+R^2(1+\overline q)\bigr]
  N^{-2\alpha/(2\alpha+d)}.
\end{align}
The corresponding network has depth $ L_N\leq C_{d,\alpha}N^{d/(2\alpha+d)}$ and satisfies
\begin{equation}\label{eq:param_norm_theorem_histo}
  \tnorm{\WB}_\infty
  \leq C_{\mathcal C,d,m,\alpha}
  \left[
    1+(1+R)N^{d/(2\alpha+d)}+N
  \right],
\end{equation}
and
\begin{equation}\label{eq:param_norm_two_theorem_histo}
\tnorm{\WB}_2
\leq C_{\mathcal C,d,m,\alpha}(1+R)
N^{1+1/[2(2\alpha+d)]}.
\end{equation}
\end{theorem}

\begin{corollary}[Sampling densities bounded below]
\label{cor:histogram_uniform}
In the setting of \Cref{thm:histogram}, assume in addition that $q_\mu\geq\underline q$ almost everywhere on $\mathcal C$ for some constant $\underline q>0$. Let $N\geq3$ and fix $c>2\alpha/(d\,\underline q\,|\mathcal C|)$. Define
\[
n_{N,c}
:=
\max\left\{
2,
\left\lfloor
\left(\frac{N}{c\log N}\right)^{1/d}
\right\rfloor
\right\},
\qquad
K_{N,c}:=n_{N,c}^d,
\qquad
\eta_{N,c}:=c_{\mathcal C}n_{N,c}^{-2\alpha},
\]
where $c_{\mathcal C}$ is defined in \eqref{eq:hist_scales}. Then the estimator in \Cref{thm:histogram} satisfies
\[
\mathbb E\!\left[
\|\widehat\Phi_{N,n_{N,c},\eta_{N,c}}-f\|_{L^2(\mu;\R^m)}^2
\right]
\leq
C_{\mathcal C,d,m,\alpha,c}\bigl[A^2+R^2(1+\overline q)\bigr]
\left(\frac{\log N}{N}\right)^{2\alpha/d}.
\]
Its depth is $O_{d,c}(N/\log N)$, and its parameters satisfy
\[
\tnorm{\WB}_\infty
\leq
C_{\mathcal C,d,m,\alpha}
\left[
1+(1+R)K_{N,c}
+K_{N,c}^{1+2\alpha/d}
\right],
\qquad
\tnorm{\WB}_2
\leq
C_{\mathcal C,d,m,\alpha}(1+R)
K_{N,c}^{1+2\alpha/d+1/(2d)}.
\]
If $\mu$ is uniform on $\mathcal C$, then $\underline q=\overline q=1/|\mathcal C|$, and the condition on $c$ reads $c>2\alpha/d$.
\end{corollary}

\begin{figure}[H]
\centering
\includegraphics[width=0.75\linewidth]{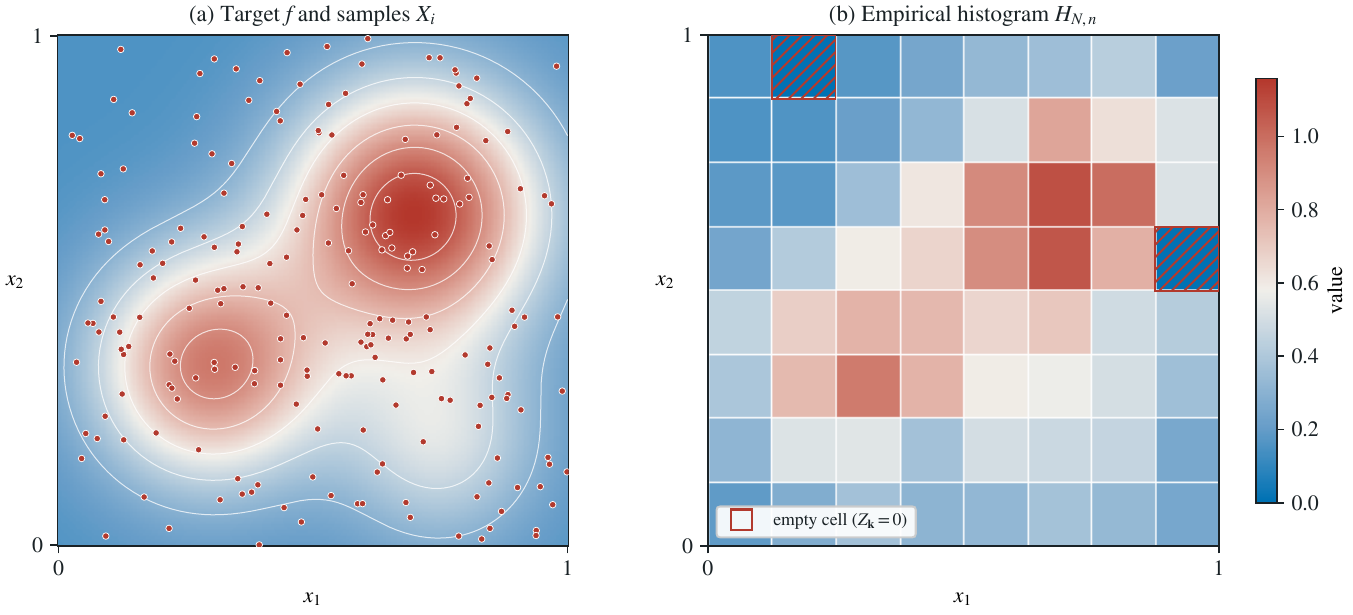}
\caption{The neural histogram in dimension $d=2$. Panel (a) shows the H\"older target $f$ and the sample locations $X_i$. Panel (b) shows the empirical average on each cell of the uniform Cartesian partition; hatched cells contain no samples and are assigned the value zero.}
\label{fig:histogram}
\end{figure}

\begin{remark}[Neural histogram: construction, risk, and complexity]
\label{rem:histogram}
\label{rem:histogram_complexity}
Dividing each side of $\mathcal C$ into $n\geq2$ equal parts produces
$K=n^d$ cells $P_{\boldsymbol k}$, whose boundaries are assigned according
to a fixed half-open convention. For each cell, set
$N_{\boldsymbol k}:=\#\{i:X_i\in P_{\boldsymbol k}\}$ and define the
empirical histogram
\begin{align}\label{eq:histogram}
H_{N,n}
:=
\sum_{\boldsymbol k}
Z_{\boldsymbol k}\mathbf 1_{P_{\boldsymbol k}},
\qquad
Z_{\boldsymbol k}
:=
\begin{cases}
\displaystyle
\frac{1}{N_{\boldsymbol k}}
\sum_{i:X_i\in P_{\boldsymbol k}}f(X_i),
&N_{\boldsymbol k}\geq1,\\[2mm]
0,&N_{\boldsymbol k}=0.
\end{cases}
\end{align}
Set $\widehat R:=\max_{\boldsymbol k}\|Z_{\boldsymbol k}\|_2$. Applying
the vector-valued extension of Proposition \ref{prop:partition},
established in the proof of Corollary \ref{cor:vector}, with the
observable bound $\widehat R$ produces a ReLU network that agrees with
$H_{N,n}$ outside a transition set $E_\eta$ satisfying
$|E_\eta|<\eta$. Since the empirical cell values and $\widehat R$ are
measurable functions of the observations, so are the resulting network
parameters. Moreover, $\widehat R\leq R$, and hence the parameter bounds
stated in terms of $R$ remain valid. The construction is illustrated in
\Cref{fig:histogram}.

The three terms in \eqref{eq:hist_risk} describe the variation of the
target inside the cells, the contribution of empty cells, and the
transition region. Indeed, writing
$p_{\boldsymbol k}:=\mu(P_{\boldsymbol k})$, the proof first gives
\[
\mathbb E\!\left[
\|H_{N,n}-f\|_{L^2(\mu;\R^m)}^2
\right]
\leq
C_{\mathcal C,d}A^2n^{-2\alpha}
+
R^2\sum_{\boldsymbol k}
p_{\boldsymbol k}(1-p_{\boldsymbol k})^N.
\]
Because the observations are noiseless, the second term represents the
error caused by empty cells. Bounding each summand by $1/(N+1)$ gives
the term $R^2n^d/(N+1)$ in \eqref{eq:hist_risk}, while the transition
region contributes at most $4R^2\overline q\,\eta$.

If, in addition, $q_\mu\geq\underline q>0$ on $\mathcal C$, every cell has probability at least $\underline q\,|\mathcal C|/K$, and therefore
\[
\sum_{\boldsymbol k}
p_{\boldsymbol k}(1-p_{\boldsymbol k})^N
\leq
\max_{\boldsymbol k}(1-p_{\boldsymbol k})^N
\leq e^{-\underline q|\mathcal C|N/K}.
\]
For uniform $\mu$, one has $\underline q=1/|\mathcal C|$ and the sum equals $(1-1/K)^N$. Choosing $K$ of order $N/\log N$ gives the rate in Corollary~\ref{cor:histogram_uniform}, with depth of the same order. By comparison, the general bounded-density estimate \eqref{eq:hist_rate} uses $n\asymp N^{1/(2\alpha+d)}$.

Ignoring target-dependent constants, the general estimate reaches expected squared population risk of order $\varepsilon$ with $N\asymp\varepsilon^{-(2\alpha+d)/(2\alpha)}$ samples and depth $L_N\lesssim\varepsilon^{-d/(2\alpha)}$. When $q_\mu$ is also bounded below, the corresponding relations are $N\asymp\varepsilon^{-d/(2\alpha)}\log(1/\varepsilon)$ and $L_N\lesssim\varepsilon^{-d/(2\alpha)}$. Thus cell probabilities bounded below yield a sharper occupancy estimate and a lower sample requirement for the explicit histogram estimator.
\end{remark}

\section{Numerical experiments}
\label{sec:numerical}

We illustrate the depth-dependent approximation estimates and the population-risk bound obtained above. No neural network is trained in these experiments. For every partition and every sample realization, the weights and biases are assigned directly by the explicit construction in Proposition \ref{prop:partition}; the resulting network is then evaluated without optimization. Consequently, the experiments isolate the behavior of the proposed construction from the effects of initialization, training, or model selection. We work on $\mathcal C=[0,1]^d$ with scalar-valued targets and report the actual network depth and the parameter norms computed from all weight matrices and bias vectors. The dashed reference lines are rescaled to the numerical curves and are intended to compare exponents rather than multiplicative constants.

To evaluate the approximation errors, we use formulas that are algebraically equivalent to the constructed networks and avoid loss of numerical precision. The parameter norms are computed directly from the network's weight matrices and bias vectors.

The deterministic $L^2$ integrals are evaluated by composite Gauss--Legendre quadrature. Each coordinate interval is split at the cell boundaries and the transition endpoints, and an eight-point Gauss--Legendre rule is applied on every resulting nondegenerate subinterval; the two-dimensional calculation uses the corresponding tensor-product rule. For the spectral evaluation of the $H^{-1}$ norm, the same subdivision is used with 24 Gauss--Legendre points per subinterval.

\subsection{Deterministic approximation}
\label{subsec:numerical_deterministic}

\begin{figure}[H]
\centering
\includegraphics[width=\linewidth]{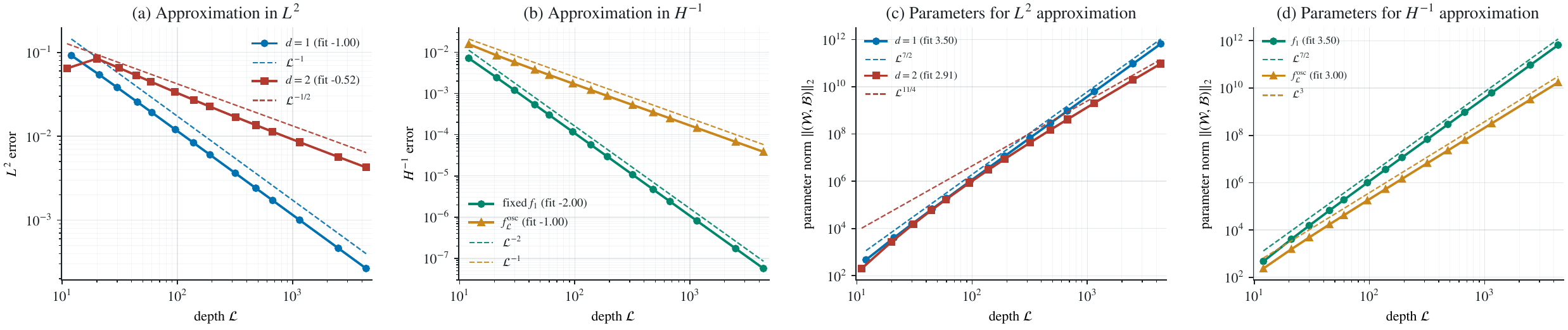}
\caption{Deterministic approximation and parameter growth for the explicit networks over a common depth range. Panel~\textup{(a)} shows the $L^2$ error in dimensions $d=1,2$, together with the rates $\mathcal L^{-1}$ and $\mathcal L^{-1/2}$ from \eqref{eq:lp_rate}. Panel~\textup{(b)} shows the $H^{-1}$ error for the fixed target $f_1$ and the family $f_{\mathcal L}^{\mathrm{osc}}$, together with the rates $\mathcal L^{-2}$ and $\mathcal L^{-1}$ from \eqref{eq:negative_w1p_rate} and \eqref{eq:negative_lp_rate}. Panel~\textup{(c)} shows $\tnorm{\WB}_2$ for the $L^2$ experiments, while panel~\textup{(d)} shows the same norm for the $H^{-1}$ experiments. In panels~\textup{(c)} and \textup{(d)}, the dashed lines indicate the growth orders supplied by the corresponding upper bounds.}
\label{fig:numerical_deterministic}
\end{figure}

All deterministic experiments cover the same depth range. We first consider two-dimensional uniform partitions with
$n\in\{2,3,4,5,6,8,10,12,16,20,24,32,48,64\}$ subdivisions along each
coordinate. Each partition therefore contains $n^2$ cells, and the
corresponding explicit networks have depths between $11$ and $4351$. The one-dimensional mesh associated with each of these values is chosen so that its depth differs from the corresponding two-dimensional depth by at most one. Hence every curve in \Cref{fig:numerical_deterministic} contains 14 resolutions and extends from depth approximately $12$ to depth approximately $4350$.

We first illustrate \eqref{eq:lp_rate} with $p=2$. In dimensions $d=1,2$, consider
\[
f_d(x):=0.4+\frac{0.3}{d}\sum_{r=1}^d\sin(2\pi x_r).
\]
In the critical case $d=p=2$, we use $\delta=1/2$ in \eqref{eq:lp_parameter_exponent}. For a partition with $n$ subdivisions in each coordinate, the refined transition choices in the proof of \Cref{thm:lp} give $\eta=\frac12n^{-2}$ for $d=1$ and $\eta=\frac12n^{-3}$ for $d=2$. Panel~\textup{(a)} of \Cref{fig:numerical_deterministic} shows the $L^2$ error of the resulting networks as a function of their depth. The fitted exponents are $-1.00$ for $d=1$ and $-0.52$ for $d=2$, in agreement with the rates $\mathcal L^{-1}$ and $\mathcal L^{-1/2}$ in \eqref{eq:lp_rate}.

Panel~\textup{(b)} considers $d=1$, $p=2$, and $s=1$. For the fixed target $f_1$, whose $W^{1,2}$ norm is independent of the network depth, \eqref{eq:negative_w1p_rate} gives an $H^{-1}$ error of order $\mathcal L^{-2}$. We use $\eta=\frac12n^{-2}$, and the fitted exponent is $-2.00$. The estimate \eqref{eq:negative_lp_rate} is illustrated with the family
\[
f_{\mathcal L}^{\mathrm{osc}}(x):=f_1(x)+0.35\sqrt{2}\sin\!\left(2\pi\frac{\mathcal L}{3}x\right).
\]
The one-dimensional construction has depth $\mathcal L=3n$, so the added sine completes one oscillation on each cell. This family is uniformly bounded in $L^2(0,1)$, whereas $\|f_{\mathcal L}^{\mathrm{osc}}\|_{W^{1,2}(0,1)}\asymp\mathcal L$. Accordingly, \eqref{eq:negative_lp_rate} gives $\mathcal L^{-1}$, and substituting the growing $W^{1,2}$ norm into \eqref{eq:negative_w1p_rate} gives the same depth dependence. With $\eta=\frac12n^{-3/2}$, the fitted exponent is $-1.00$.

The $H^{-1}$ errors are computed from the Dirichlet sine expansion
\[
\|g\|_{H^{-1}(0,1)}^2
=\sum_{\nu\geq1}\frac{|\langle g,\sqrt{2}\sin(\pi\nu\,\cdot)\rangle|^2}{1+\pi^2\nu^2}.
\]
At a mesh resolution $n$, the series is truncated after $M=\max\{900,2n+128\}$ modes; the largest experiment uses $M=3028$ modes. This includes the mode $2n$ appearing in $f_{\mathcal L}^{\mathrm{osc}}$. The finite spectral sum approximates the squared $H^{-1}$ norm from below, apart from the numerical error in the computed coefficients.

Panels~\textup{(c)} and \textup{(d)} show the Euclidean norm $\tnorm{\WB}_2$ of the same explicit networks. The reference orders supplied by the refined estimates are $\mathcal L^{7/2}$ and $\mathcal L^{11/4}$ for the $L^2$ experiments in dimensions one and two, respectively, and $\mathcal L^{7/2}$ and $\mathcal L^3$ for the fixed and oscillatory targets in the $H^{-1}$ experiments. Thus the error and parameter growth can be compared over the same depth range.

\subsection{Statistical estimation from samples}
\label{subsec:numerical_generalization}

We next consider the sample-dependent network in \Cref{thm:histogram}. Let $\mu$ be the uniform probability measure on $[0,1]^d$ and set $\alpha=3/4$. To represent H\"older variation over several spatial scales, define $\tau(t):=2\operatorname{dist}(t,\mathbb Z)$ and
\[
f_\alpha(x):=0.15+\frac{0.70}{dC_J}\sum_{r=1}^d\sum_{j=0}^{J-1}2^{-\alpha j}\tau(2^jx_r+\theta_{r,j}),
\qquad
C_J:=\sum_{j=0}^{J-1}2^{-\alpha j},
\]
where $J=11$ and $\theta_{r,j}:=0.173\,r(j+1)$. Because the series is truncated, this target is Lipschitz and therefore belongs to $C^{0,\alpha}([0,1]^d)$; its coefficients reproduce $\alpha$-H\"older scaling over the spatial resolutions tested here. For every $N$, we use the choices in Corollary~\ref{cor:histogram_uniform} with $c=2$. Since $\mu$ is uniform on $[0,1]^d$, we have $\underline q=|\mathcal C|=1$, so the condition on $c$ reads $c>2\alpha/d$; with $\alpha=3/4$, it holds in both dimensions. Thus,
\[
n_{N,2}
:=
\max\left\{
2,
\left\lfloor
\left(\frac{N}{2\log N}\right)^{1/d}
\right\rfloor
\right\},
\qquad
\eta_{N,2}
:=
\frac12 n_{N,2}^{-2\alpha}.
\]
Cell values are computed from noiseless observations and empty cells are
assigned the value zero. We take $N=2^5,\ldots,2^{13}$ for $d=1$ and
$N=2^7,\ldots,2^{15}$ for $d=2$. At each sample size, the reported
population risk averages $200$ independent realizations of the training
sample. For every realization, the integral with respect to $\mu$ is
approximated using the same scrambled Sobol rule with $2^{15}$ points.
The vertical bars in panels~\textup{(a)} and \textup{(b)} are
normal-approximation $95\%$ confidence intervals for the outer
expectation, conditional on the fixed Sobol integration rule.

Panels~\textup{(a)} and \textup{(b)} compare the estimated population
risk with the rates in Corollary~\ref{cor:histogram_uniform}, namely
$(\log N/N)^{3/2}$ in dimension one and $(\log N/N)^{3/4}$ in dimension
two. Panels~\textup{(c)} and \textup{(d)} report the sample means of
$\tnorm{\WB}_\infty$ and $\tnorm{\WB}_2$. The corresponding
parameter bounds have orders $(N/\log N)^{5/2}$ and
$(N/\log N)^3$ in dimension one, and $(N/\log N)^{7/4}$ and
$(N/\log N)^2$ in dimension two.

\begin{figure}[H]
\centering
\includegraphics[width=\linewidth]{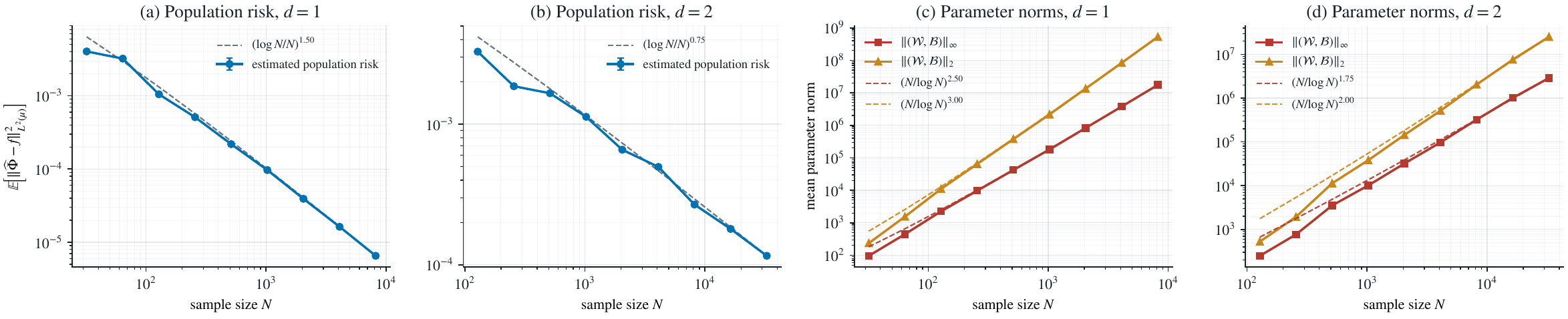}
\caption{Population risk and parameter norms under uniform sampling. Panels~\textup{(a)} and \textup{(b)} show the Monte Carlo estimate of $\mathbb E[ \|\widehat\Phi_{N,n_{N,2},\eta_{N,2}}-f_\alpha\|_{L^2(\mu)}^2 ]$ in dimensions $d=1$ and $d=2$. Each point averages $200$ independent training samples, and the vertical bars give $95\%$ confidence intervals conditional on the fixed Sobol integration rule. The dashed curves show the rates $(\log N/N)^{3/2}$ and $(\log N/N)^{3/4}$ from Corollary~\ref{cor:histogram_uniform}. Panels~\textup{(c)} and \textup{(d)} show the sample means of $\tnorm{\WB}_\infty$ and $\tnorm{\WB}_2$ over the same realizations. The dashed curves indicate the corresponding parameter-growth bounds from the corollary.} \label{fig:numerical_generalization}
\end{figure}

\section{Discussion and perspectives}
\label{sec:discussion}

In this paper, we have established qualitative universal approximation results and quantitative estimates for the approximation error, depth, and parameter norms of deep ReLU networks of fixed narrow width. We have also obtained a statistical-estimation result, including explicit population-risk and architectural bounds, for a sample-dependent neural estimator. The cornerstone of these results is the cellwise representation of Cartesian partitions: outside a transition set of arbitrarily small measure, the network assigns a distinct scalar address to each cell and then attaches a prescribed value to that address. The same geometric mechanism applies to scalar and vector targets, strong and negative Sobolev norms, and deterministic and empirical cell values. The rates arise from cell approximation, cancellation, and histogram estimates, while their realization through a common explicit narrow-network construction makes it possible to track depth and parameter norms simultaneously. This quantitative structure provides a natural starting point for investigating sharper depth--parameter tradeoffs and corresponding lower bounds. Several directions suggested by this construction deserve further study.

\smallskip
\smallskip
\noindent\textbf{Depth--parameter balance.}
The construction reveals a quantitative interaction between depth and parameter magnitude: refining the mesh increases the number of layers, while reducing the transition region increases the size of the affine coefficients. A natural problem is to characterize the attainable joint dependence of the approximation error, the depth, and the norms $\tnorm{\WB}_\infty$ and $\tnorm{\WB}_2$ for networks of fixed width. Lower bounds relating these quantities would clarify which features of the present estimates are intrinsic to narrow architectures and which arise from the particular cellwise construction. Remark~\ref{rem:encodable} provides such a lower bound for the relation between error and depth when the coefficients are encodable; lower bounds involving $\tnorm{\WB}_\infty$ and $\tnorm{\WB}_2$ are not addressed here.

\smallskip
\noindent\textbf{Beyond uniform partitions.}
Adaptive and anisotropic Cartesian partitions could allocate cells according to the local variation of the target or the sampling density. This may lead to sharper function-dependent and data-dependent estimates. Extending the construction to polyhedral, simplicial, or Voronoi partitions would also connect the cellwise mechanism with other local approximation procedures.

\smallskip
\noindent\textbf{Higher-order cell models.}
The present construction assigns one constant value to each cell. A richer representation could retain both the cell address and suitable local coordinates, allowing the network to reproduce affine or polynomial approximations inside each cell. Such extensions may convert additional regularity of the target into improved approximation and statistical rates while preserving the geometric structure of the construction.

\smallskip
\noindent\textbf{Statistical extensions.}
For noisy observations, the empirical cell values acquire a variance contribution that must be balanced with the cellwise approximation and transition errors. Data-dependent partitions could additionally exploit nonuniform sampling densities and spatially varying regularity. The explicit dependence of the network parameters on the empirical cell values also provides a concrete starting point for studying stable implementations and training procedures associated with the construction.

\smallskip
\noindent\textbf{Weak approximation and PDEs.}
The estimates in negative Sobolev norms arise from cellwise cancellation and suggest applications in problems where weak convergence is the natural accuracy criterion. Combining the geometric representation with conservation constraints, multiscale partitions, or problem-dependent test spaces may lead to network constructions adapted to weak formulations of partial differential equations and other distributional approximation problems.

\section*{Acknowledgments}
The authors wish to express their gratitude to D. Ruiz-Balet and A. Alcalde for their insightful discussions and to A. \'Alvarez-L\'opez and T. Crin-Barat for critically reviewing earlier versions of the manuscript.
\medbreak
M. Hern\'{a}ndez is supported in part by NSF grant No. 2529107. 

E. Zuazua was partially supported by the European Research Council (ERC) under the European Union's Horizon Europe research and innovation programme (grant agreement No.~101096251-CoDeFeL); by the Alexander von Humboldt Professorship program; the European Union's Horizon Europe MSCA project ModConFlex (HORIZON-MSCA-2021-DN-01, project 101073558); the Transregio 154 Project ``Mathematical Modelling, Simulation and Optimization Using the Example of Gas Networks'' of the DFG; the AFOSR 24IOE027 project; the SURE-AI Norwegian Centre for Sustainable, Risk-Averse, and Ethical AI grant 357482, Research Council of Norway; by the Grant PID2023-146872OB-I00-DyCMaMod of MICIU (Spain), by the COST Actions CA24122 -- Multiscale Stochastics, Patterns, and Analysis of Combinatorial Environments and CA24136 -- Interactions between Control Theory and Machine Learning and by the Basque Government through the consolidated research group ”CMRG-Computational Mathematics Research Group” under Grant IT1856-26.

\section{Proofs of the main results}
\label{sec:proofs}

\begin{proof}[\textbf{Proof of Proposition \ref{prop:partition}}]
If $K=1$, the constant network $\Phi_\eta\equiv z_{\boldsymbol 0}$ and $E_\eta=\varnothing$ satisfy the conclusions. We henceforth assume $K\geq2$; then $\Gamma>0$. The construction is the composition of two scalar maps. The first map, denoted by $\phi_\eta$, assigns a different number in $\{1,\ldots,K\}$ to each cell outside a small exceptional set. The second map, denoted by $D$, sends these numbers to the prescribed values $z_{\boldsymbol k}$. Thus the final map is $\Phi_\eta=D\circ\phi_\eta$. Step 1 defines $\phi_\eta$, Step 2 gives its explicit width-$(d+1)$ realization, and Step 3 constructs $D$.

\smallskip
\noindent\emph{Step 1: coordinate staircases and cellwise collapse.}
Set
\begin{align}\label{eq:rho}
  \rho_\eta
  :=\min\left\{\frac{\underline h}{2},
    \frac{\eta}{2|\mathcal C|\Gamma}\right\}>0.
\end{align}
For $1\leq r\leq d$ and $1\leq j<n_r$, define $ E_{r,j} :=\{x\in\mathcal C:t_{r,j}-\rho_\eta<x_r\leq t_{r,j}\},$ and set
\begin{equation}\label{eq:definition_E_eta}
  E_\eta
  :=\bigcup_{r=1}^{d}\bigcup_{j=1}^{n_r-1}
  E_{r,j}.
\end{equation}
Since $j\geq1$ and $\rho_\eta\leq\underline h/2$, we have that $ t_{r,j}-a_r
  \geq t_{r,1}-a_r
  \geq\underline h
  \geq2\rho_\eta.$ In particular, $t_{r,j}-\rho_\eta\geq a_r$, and hence
\begin{equation*}
  |E_{r,j}|
  =\rho_\eta\prod_{s\neq r}H_s
  =\rho_\eta\frac{|\mathcal C|}{H_r}.
\end{equation*}
Therefore,
\begin{align}\label{eq:transition_measure}
  |E_\eta|
  \leq\rho_\eta\sum_{r=1}^{d}(n_r-1)\frac{|\mathcal C|}{H_r}
  =|\mathcal C|\Gamma\rho_\eta
  \leq\frac{\eta}{2}<\eta.
\end{align}

Now, for every coordinate interface $x_r=t_{r,j}$, define
\begin{equation*}
  \vartheta_{r,j}(t)
  :=\frac{1}{\rho_\eta}
  \bigl[\sigma(t-(t_{r,j}-\rho_\eta))-\sigma(t-t_{r,j})\bigr].
\end{equation*}
The two ReLU terms are associated with the parallel hyperplanes $x_r=t_{r,j}-\rho_\eta$ and $x_r=t_{r,j}$. Directly from the definition of $\sigma$,
\begin{equation*}
  \vartheta_{r,j}(t)
  =\begin{cases}
    0,&t\leq t_{r,j}-\rho_\eta,\\
    \dfrac{t-(t_{r,j}-\rho_\eta)}{\rho_\eta},
      &t_{r,j}-\rho_\eta<t<t_{r,j},\\[2mm]
    1,&t\geq t_{r,j}.
  \end{cases}
\end{equation*}
Thus, $0<\vartheta_{r,j}(t)<1$ can occur only when $t_{r,j}-\rho_\eta<t<t_{r,j}$; see \Cref{fig:hyperplane_step}.

\begin{figure}[ht]
\centering
\includegraphics[width=0.98\linewidth]{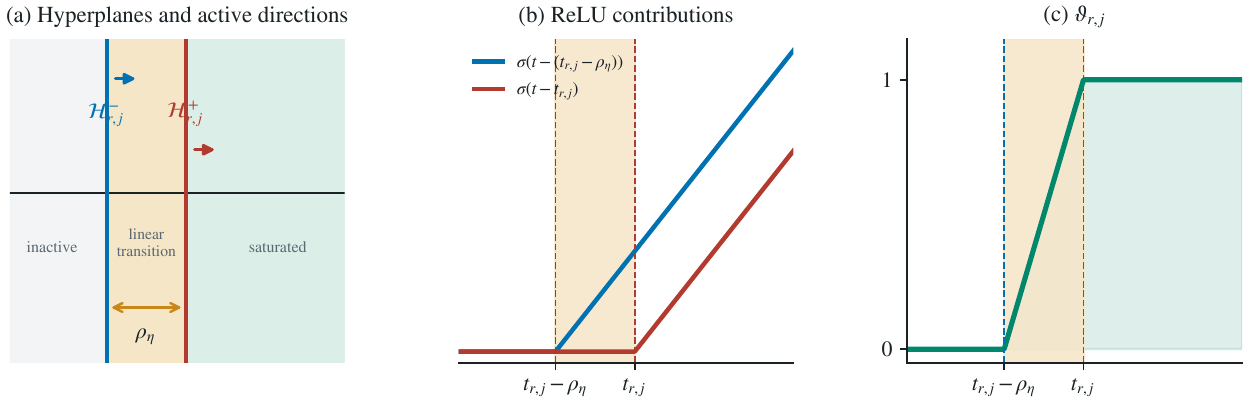}
\caption{Contribution associated with one coordinate interface. The arrows
in panel (a) indicate the active half-spaces of the two ReLU terms. Their
normalized difference is zero for $t\leq t_{r,j}-\rho_\eta$, varies linearly
for $t_{r,j}-\rho_\eta<t<t_{r,j}$, and equals one for
$t\geq t_{r,j}$.}
\label{fig:hyperplane_step}
\end{figure}

For $r=1,\ldots,d$, define the coordinate staircase
\begin{align}\label{eq:staircase}
  S_r(t)
  :=\sum_{j=1}^{n_r-1}\vartheta_{r,j}(t)
  =\frac{1}{\rho_\eta}\sum_{j=1}^{n_r-1}
  \bigl[\sigma(t-(t_{r,j}-\rho_\eta))-\sigma(t-t_{r,j})\bigr].
\end{align}
If $n_r=1$, the sum is empty and $S_r\equiv0$. Since $0\leq\vartheta_{r,j}\leq1$, for every $r\in\{1,\ldots,d\}$ one has
\begin{equation*}
  0\leq S_r(t)\leq n_r-1
  \qquad\text{for every }t\in[a_r,b_r].
\end{equation*}
Moreover, fix $\boldsymbol k\in\mathcal I$, $x\in P_{\boldsymbol k}\setminus E_\eta$, and $r\in\{1,\ldots,d\}$. If $1\leq j\leq k_r$, then $x_r\geq t_{r,k_r}\geq t_{r,j}$ and hence $\vartheta_{r,j}(x_r)=1$. If $k_r<j<n_r$, then $x_r\leq t_{r,k_r+1}\leq t_{r,j}$; since $x\notin E_{r,j}$, this implies $x_r\leq t_{r,j}-\rho_\eta$ and hence $\vartheta_{r,j}(x_r)=0$. Therefore,
\begin{equation*}
  S_r(x_r)=\sum_{j=1}^{n_r-1}\vartheta_{r,j}(x_r)=k_r
  \qquad
  \text{for every }\boldsymbol k\in\mathcal I,\ 
  x\in P_{\boldsymbol k}\setminus E_\eta,\ 
  r\in\{1,\ldots,d\}.
\end{equation*}

To distinguish the cells, set $c_1:=1,$ and $c_r:=\prod_{s=1}^{r-1}n_s,
  \quad 2\leq r\leq d.$ Since $c_{r+1}=c_rn_r\geq c_r$ and $n_d=\max_r n_r$, we have that  \begin{equation}\label{eq:bound_c_r}
 \max_{1\leq r\leq d}c_r=c_d=\frac{K}{n_d}.
\end{equation}
Define the scalar map
\begin{align}\label{eq:encoder}
\phi_\eta(x):=1+\sum_{r=1}^{d}c_rS_r(x_r).
\end{align}
For $x\in P_{\boldsymbol k}\setminus E_\eta$, it follows that $\phi_\eta(x)
  =\ell(\boldsymbol k)
  :=1+\sum_{r=1}^{d}c_rk_r.$ We verify explicitly that these values distinguish the cells. If $\ell(\boldsymbol k)=\ell(\boldsymbol k')$, reducing this equality modulo $n_1$ gives $k_1=k_1'$. Subtracting these equal terms, dividing by $n_1$, and then reducing modulo $n_2$ gives $k_2=k_2'$. Iterating this argument yields $\boldsymbol k=\boldsymbol k'$. Thus $\ell$ is injective. Moreover,
\begin{equation*}
  0\leq\sum_{r=1}^{d}c_rk_r
  \leq\sum_{r=1}^{d}c_r(n_r-1)=K-1,
\end{equation*}
where the last identity follows by telescoping from $c_{r+1}=c_rn_r$. Since $\mathcal I$ and $\{1,\ldots,K\}$ both have cardinality $K$, the map $\boldsymbol k\mapsto\ell(\boldsymbol k)$ is a bijection from $\mathcal I$ onto $\{1,\ldots,K\}$. The same bounds, together with $0\leq S_r\leq n_r-1$, show that $1\leq\phi_\eta\leq K$ on $\mathcal C$. Consequently, $\phi_\eta$ is constant on every $P_{\boldsymbol k}\setminus E_\eta$ and takes distinct values on distinct cells; see \Cref{fig:collapse}.

\begin{figure}[ht]
\centering
\includegraphics[width=0.98\linewidth]{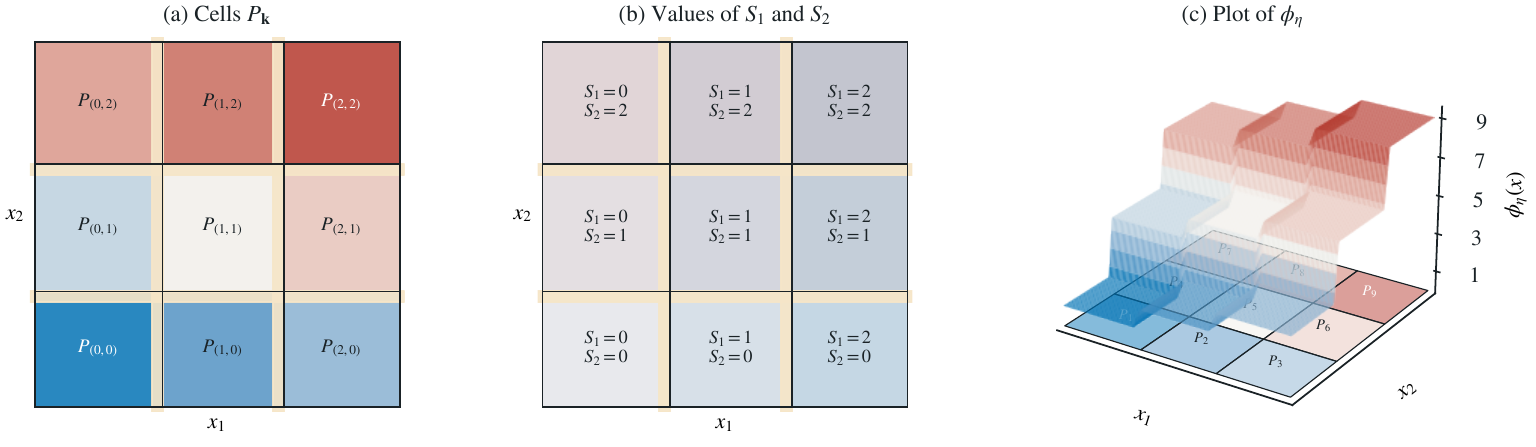}
\caption{Cellwise action of the geometric map in dimension $d=2$, with
$n_1=n_2=3$. Panel (a) identifies the Cartesian cells
$P_{\boldsymbol k}$. Panel (b) records the constant values of the coordinate
staircases $S_1$ and $S_2$ away from the transition set. Panel (c) shows the graph of
$\phi_\eta(x)=1+S_1(x_1)+3S_2(x_2)$. On each
$P_{\boldsymbol k}\setminus E_\eta$, its plateau value is the scalar address
$\ell(\boldsymbol k)\in\{1,\ldots,9\}$.}
\label{fig:collapse}
\end{figure}

\smallskip
\noindent\emph{Step 2: width-$(d+1)$ realization of $\phi_\eta$.}
The map $\phi_\eta$ defined in Step 1 has the desired cellwise behavior: it is constant on every $P_{\boldsymbol k}\setminus E_\eta$ and takes distinct values on distinct cells. However, the representation in \eqref{eq:encoder} does not directly provide a ReLU MLP of width $d+1$. In this step, we construct explicitly an equivalent realization of $\phi_\eta$ with width at most $d+1$. The initial layer stores the shifted coordinates in its first $d$ components and the value $1$ in its last component. The block associated with coordinate $r$ then adds $c_rS_r(x_r)$ to the last component while leaving unchanged the coordinates that have not yet been used.

Define the initial hidden-layer map $\mathcal T_0:\R^d\to\R^{d+1}$ by
\begin{equation*}
  \mathcal T_0(x)
  :=\vecsigma(x_1-a_1,\ldots,x_d-a_d,1)
  =:(u_1(x),\ldots,u_d(x),q_0).
\end{equation*}
Thus $u_r(x)=\sigma(x_r-a_r)$ for every $x\in\R^d$ and $q_0=1$. Fix $x\in\mathcal C$. Then $u_r(x)=x_r-a_r\geq0$; for brevity, write $u_r:=u_r(x)$. For $z\in\R^{d+1}$, let $[z]_s$ denote its $s$-th component.

We first construct the blocks that we are going to use to write $\phi_\eta$.  For $r\in\{1,\ldots,d\}$, set $\mathcal T_r:=\operatorname{Id}_{\R^{d+1}}$ if $n_r=1$. If $n_r\geq2$, set $m_r:=n_r-1$ and define
\begin{equation*}
  \alpha_{r,j}:=t_{r,j}-a_r-\rho_\eta,
  \qquad
  \beta_{r,j}:=t_{r,j}-a_r,
  \qquad 1\leq j\leq m_r,
\end{equation*}
where $\rho_\eta$ was introduced in \eqref{eq:rho} and define
\begin{equation*}
  \delta_{r,j}
  :=
  \begin{cases}
    \alpha_{r,j+1}-\beta_{r,j}
    =t_{r,j+1}-t_{r,j}-\rho_\eta,
      &1\leq j<m_r,\\
    0,&j=m_r.
  \end{cases}
\end{equation*}
For $y=(y_1,\ldots,y_d,q)\in\R^{d+1}$, define
\begin{equation*}
  \mathcal A_{r,0}(y)
  :=\vecsigma(
    y_1,\ldots,y_{r-1},
    y_r-\alpha_{r,1},
    y_{r+1},\ldots,y_d,q
  ),
\end{equation*}
\begin{equation*}
  \mathcal A_r(y)
  :=\vecsigma\left(
    y_1,\ldots,y_{r-1},
    y_r-\rho_\eta,
    y_{r+1},\ldots,y_d,
    q+\frac{c_r}{\rho_\eta}y_r
  \right),
\end{equation*}
where the $c_r$'s were previously defined in \textit{Step 1}. For $1\leq j\leq m_r$, we introduce
\begin{equation*}
  \mathcal B_{r,j}(y)
  :=\vecsigma\left(
    y_1,\ldots,y_{r-1},
    y_r-\delta_{r,j},
    y_{r+1},\ldots,y_d,
    q-\frac{c_r}{\rho_\eta}y_r
  \right).
\end{equation*}
When $n_r\geq2$, define
\begin{equation}\label{eq:definition_T}
  \mathcal T_r
  :=
  (\mathcal B_{r,m_r}\circ\mathcal A_r)
  \circ\cdots\circ
  (\mathcal B_{r,1}\circ\mathcal A_r)
  \circ\mathcal A_{r,0}.
\end{equation}
The map $\mathcal T_r$ is designed to add the contribution associated with the $r$-th coordinate to the last component. More precisely, for each $j\in\{1,\ldots,m_r\}$, the composition $\mathcal B_{r,j}\circ\mathcal A_r$ increases the last component by $c_r\vartheta_{r,j}(x_r)$, while the subtraction of $\delta_{r,j}$ from the $r$-th component prepares the input for the next pair. Consequently, after all $m_r$ pairs have been applied, $\mathcal T_r$ increases the last component by $c_r\sum_{j=1}^{m_r}\vartheta_{r,j}(x_r)
  =c_rS_r(x_r),$
and leaves every component with index different from $r$ and $d+1$ unchanged. This identity will be verified below.

We next prove that the last component of the successive compositions coincides with the function $\phi_\eta$ defined in Step 1. More precisely, we prove by induction on $r\in\{1,\ldots,d\}$ that
\begin{align}\label{eq:coordinate_block_accumulation}
  \left[
    (\mathcal T_r\circ\cdots\circ
     \mathcal T_1\circ\mathcal T_0)(x)
  \right]_{d+1}
  =
  1+\sum_{s=1}^{r}c_sS_s(x_s),
\end{align}
and
\begin{align}\label{eq:coordinate_block_preservation}
  \left[
    (\mathcal T_r\circ\cdots\circ
     \mathcal T_1\circ\mathcal T_0)(x)
  \right]_{\ell}
  =u_\ell,
  \qquad r<\ell\leq d.
\end{align}
Before any coordinate block is applied, these identities reduce to
\begin{equation*}
  [\mathcal T_0(x)]_{d+1}=1,
  \qquad
  [\mathcal T_0(x)]_\ell=u_\ell,
  \quad 1\leq\ell\leq d.
\end{equation*}

Fix $r\in\{1,\ldots,d\}$. If $r=1$, the input of $\mathcal T_1$ is $\mathcal T_0(x)$, whose first and $(d+1)$-st components are $u_1$ and $1$, respectively. If $r\geq2$, assume \eqref{eq:coordinate_block_accumulation} and \eqref{eq:coordinate_block_preservation} hold with $r$ replaced by $r-1$. If $n_r=1$, then $S_r\equiv0$ and $\mathcal T_r=\operatorname{Id}_{\R^{d+1}}$, so \eqref{eq:coordinate_block_accumulation} and \eqref{eq:coordinate_block_preservation} hold for the index $r$. Suppose now that $n_r\geq2$. When $r\geq2$, the induction hypothesis gives
\begin{equation*}
  \left[
    (\mathcal T_{r-1}\circ\cdots\circ\mathcal T_1\circ\mathcal T_0)(x)
  \right]_r
  =u_r
\end{equation*}
and
\begin{equation*}
  \left[
    (\mathcal T_{r-1}\circ\cdots\circ\mathcal T_1\circ\mathcal T_0)(x)
  \right]_{d+1}
  =1+\sum_{s=1}^{r-1}c_sS_s(x_s).
\end{equation*}
Thus, in both cases, the $r$-th component to which $\mathcal T_r$ is applied is $u_r$, and the corresponding last component is $q_{r,0}
  :=1+\sum_{s=1}^{r-1}c_sS_s(x_s)
  \geq1.$ Evaluating the explicit composition defining $\mathcal T_r$ in \eqref{eq:definition_T}, from right to left, gives the following recursion for its $r$-th and last components:
\begin{equation*}
  v_{r,1}:=\sigma(u_r-\alpha_{r,1}),
\end{equation*}
and, for $1\leq j\leq m_r$,
\begin{align*}
  v_{r,j}^{+}
  :=\sigma(v_{r,j}-\rho_\eta),\qquad
  q_{r,j}^{+}
  :=\sigma\left(
    q_{r,j-1}+\frac{c_r}{\rho_\eta}v_{r,j}
  \right),\qquad
  q_{r,j}
  :=\sigma\left(
    q_{r,j}^{+}-\frac{c_r}{\rho_\eta}v_{r,j}^{+}
  \right),
\end{align*}
while, for $j<m_r$,
\begin{equation*}
  v_{r,j+1}
  :=\sigma(v_{r,j}^{+}-\delta_{r,j}).
\end{equation*}
These identities are exactly the corresponding components of $\mathcal A_{r,0}$, $\mathcal A_r$, and $\mathcal B_{r,j}$, in the order prescribed by $\mathcal T_r$. We now identify these components. First, $ v_{r,1}=\sigma(u_r-\alpha_{r,1}).$ For every $j<m_r$,
\begin{equation*}
  \delta_{r,j}
  \geq\underline h-\rho_\eta
  \geq\frac{\underline h}{2}>0.
\end{equation*}
Assume, for some $j<m_r$, that  $v_{r,j}=\sigma(u_r-\alpha_{r,j}).$ Since $\beta_{r,j}=\alpha_{r,j}+\rho_\eta$ and $\rho_\eta>0$,
\begin{align*}
  v_{r,j}^{+}=\sigma(v_{r,j}-\rho_\eta)=\sigma\bigl(\sigma(u_r-\alpha_{r,j})-\rho_\eta\bigr)
  =\sigma(u_r-\beta_{r,j}).
\end{align*}
Moreover, since $\alpha_{r,j+1}
  =\beta_{r,j}+\delta_{r,j},$ we obtain
\begin{align*}
  v_{r,j+1}
  =\sigma(v_{r,j}^{+}-\delta_{r,j})
  =\sigma\bigl(\sigma(u_r-\beta_{r,j})-\delta_{r,j}\bigr)
  =\sigma(u_r-\beta_{r,j}-\delta_{r,j})
  =\sigma(u_r-\alpha_{r,j+1}).
\end{align*}
Therefore, induction gives
\begin{align}\label{eq:encoder_registers}
  v_{r,j}
  =\sigma(u_r-\alpha_{r,j}),\qquad
  v_{r,j}^{+}
  =\sigma(u_r-\beta_{r,j}),
  \qquad 1\leq j\leq m_r.
\end{align}
In particular, $v_{r,j}\geq v_{r,j}^{+}\geq0$. Suppose that $q_{r,j-1}\geq1$. Then the arguments of the ReLUs defining $q_{r,j}^{+}$ and $q_{r,j}$ satisfy $q_{r,j-1}+\frac{c_r}{\rho_\eta}v_{r,j}\geq1$ and
\begin{equation*}
  q_{r,j}^{+}-\frac{c_r}{\rho_\eta}v_{r,j}^{+}
  =
  q_{r,j-1}
  +\frac{c_r}{\rho_\eta}
   (v_{r,j}-v_{r,j}^{+})
  \geq1.
\end{equation*}
Consequently, these ReLUs act as the identity, and
\begin{align}\label{eq:encoder_increment}
  q_{r,j}
  =q_{r,j-1}
    +\frac{c_r}{\rho_\eta}
      (v_{r,j}-v_{r,j}^{+})=q_{r,j-1}+c_r\vartheta_{r,j}(x_r).
\end{align}
It follows that $q_{r,j}\geq q_{r,j-1}\geq1$, so the argument applies successively for $j=1,\ldots,m_r$. Summing \eqref{eq:encoder_increment} over $j$ and using \eqref{eq:staircase} gives
\begin{equation*}
  q_{r,m_r}
  =
  q_{r,0}+c_rS_r(x_r)
  =
  1+\sum_{s=1}^{r}c_sS_s(x_s).
\end{equation*}
By the definition of $\mathcal T_r$, we have that $\left[
    (\mathcal T_r\circ\cdots\circ\mathcal T_1\circ\mathcal T_0)(x)
  \right]_{d+1}
  =q_{r,m_r}.$ Moreover, every input to a hidden-layer map belongs to $[0,\infty)^{d+1}$, because it is the output of a componentwise ReLU. For $r<\ell\leq d$, the explicit formulas defining the maps in $\mathcal T_r$ give
\begin{equation*}
  [\mathcal A_{r,0}(y)]_\ell
  =[\mathcal A_r(y)]_\ell
  =[\mathcal B_{r,j}(y)]_\ell
  =\sigma(y_\ell)=y_\ell,
  \qquad y\in[0,\infty)^{d+1}.
\end{equation*}
Hence the coordinates that have not yet been treated remain equal to $u_\ell$. This completes the induction.

Taking $r=d$ in \eqref{eq:coordinate_block_accumulation}, define the affine
output map $\pi:\R^{d+1}\to\R$ such that $\pi(y_1,\ldots,y_d,q):=q$, i.e., the projection of the last component. Then $\phi_\eta(x)=(\pi\circ\mathcal T_d\circ\cdots\circ\mathcal T_1\circ\mathcal T_0)(x)$ for every $x\in\mathcal C$. Every hidden-layer map in this composition has codomain $\R^{d+1}$, so the resulting network has width $d+1$. The map $\mathcal T_0$ contributes one hidden layer. For every $r$ with $n_r\geq2$, the map $\mathcal A_{r,0}$ contributes one hidden layer and the $n_r-1$ pairs $(\mathcal A_r,\mathcal B_{r,j})$ contribute $2(n_r-1)$ hidden layers. The affine output map $\pi$ contributes the output layer. Therefore,
\begin{align}\label{eq:encoder_depth}
  L_\phi\leq2+\sum_{r:\,n_r\geq2}(2n_r-1)\leq2+2\sum_{r=1}^{d}n_r-d
  \leq2K+d.
\end{align}
For the last inequality, we used $\sum_{r=1}^{d}n_r\leq K+d-1$, which follows by iterating $ab\geq a+b-1$ for positive integers.

We now estimate the parameters appearing in the realization of $\phi_\eta$. Set $M_{\mathcal C}
  :=
  1+\max_{1\leq r\leq d}|a_r|
   +\max_{1\leq r\leq d}H_r.$ The nonzero weights of $\mathcal T_0$, $\mathcal A_{r,0}$, and $\pi$ have absolute value one. The biases of $\mathcal T_0$ are $-a_1,\ldots,-a_d$ and $1$. Moreover,
\begin{equation*}
  0<\rho_\eta\leq\frac{\underline h}{2}
  \leq\frac{H_r}{2},
\end{equation*}
and hence $ 0<\alpha_{r,1}
  =t_{r,1}-a_r-\rho_\eta
  \leq H_r.$ For $j<m_r$, we have $0<\delta_{r,j}
  =t_{r,j+1}-t_{r,j}-\rho_\eta
  \leq H_r,$ while $\delta_{r,m_r}=0$. Therefore, all weights and biases appearing in $\mathcal T_0$, $\mathcal A_{r,0}$, and $\pi$, as well as the biases appearing in $\mathcal A_r$ and $\mathcal B_{r,j}$, are bounded by $M_{\mathcal C}$.

The remaining nonzero coefficients in $\mathcal A_r$ and $\mathcal B_{r,j}$ are $\frac{c_r}{\rho_\eta}$ and $-\frac{c_r}{\rho_\eta},$ respectively. Consequently,
\begin{equation*}
  \tnorm{(\mathcal W_\phi,\mathcal B_\phi)}_\infty
  \leq
  M_{\mathcal C}
  +\max_{1\leq r\leq d}\frac{c_r}{\rho_\eta}.
\end{equation*}
Since \eqref{eq:bound_c_r} and $ \rho_\eta^{-1}
  =
  \max\left\{
    \frac{2}{\underline h},
    \frac{2|\mathcal C|\Gamma}{\eta}
  \right\}\leq
  2\left(
    \underline h^{-1}
    +\frac{|\mathcal C|\Gamma}{\eta}
  \right),$ we obtain
\begin{align}\label{eq:encoder_param}
  \tnorm{(\mathcal W_\phi,\mathcal B_\phi)}_\infty
  \leq C_{\mathcal C,d}
  \left[
    1+\frac{K}{n_d}
    \left(
      \underline h^{-1}
      +\frac{|\mathcal C|\Gamma}{\eta}
    \right)
  \right].
\end{align}

\smallskip
\noindent\emph{Step 3: assignment of the prescribed values.}
The map $\phi_\eta$ constructed in the previous steps assigns the distinct value $\ell(\boldsymbol k)\in\{1,\ldots,K\}$ to every $P_{\boldsymbol k}\setminus E_\eta$. It remains to construct a scalar ReLU network mapping each $\ell(\boldsymbol k)$ to the prescribed value $z_{\boldsymbol k}$. Define $\gamma_{\ell(\boldsymbol k)}:=z_{\boldsymbol k},$ for every $\boldsymbol k\in\mathcal I$. Since $\boldsymbol k\mapsto\ell(\boldsymbol k)$ is a bijection from $\mathcal I$ onto $\{1,\ldots,K\}$, this defines $\gamma_j$ for every $j\in\{1,\ldots,K\}$. Let $D:[1,K]\to\R$ be the continuous function satisfying
\begin{equation*}
  D(j)=\gamma_j,
  \qquad j=1,\ldots,K,
\end{equation*}
and being affine on every interval $[j,j+1]$. Consequently, $ D(\ell(\boldsymbol k))
  =\gamma_{\ell(\boldsymbol k)}
  =z_{\boldsymbol k}.$ Moreover, each interval $[j,j+1]$ is mapped to the segment joining $\gamma_j$ and $\gamma_{j+1}$. Since $\gamma_j\in[-R,R]$, one has $|D(s)|\leq R,$ for every $s\in[1,K]$. 
  
  Assume first that $K\geq3$. For $s\in[1,K]$, set $t:=s-1\in[0,K-1]$ and define
\begin{equation*}
  m_j:=\gamma_{j+1}-\gamma_j,
  \quad 1\leq j<K,
  \qquad
  a_j:=m_{j+1}-m_j,
  \quad 1\leq j<K-1.
\end{equation*}
Here, $m_j$ is the slope of $D$ on $[j,j+1]$, while $a_j$ is the change of slope at $j+1$. The standard ReLU representation of this piecewise-affine function is
\begin{align}\label{eq:spline}
  D(s)
  =\gamma_1+m_1t
   +\sum_{j=1}^{K-2}a_j\sigma(t-j),
  \qquad 1\leq s\leq K.
\end{align}

We construct a width-two realization of $D$ by adding the ReLU terms in \eqref{eq:spline} one at a time. At the $j$-th stage, the first neuron equals $\sigma(t-j)$, and the second neuron equals the part of $D(s)$ already computed, shifted by a positive constant. The next layer adds $a_j\sigma(t-j)$ to the second neuron and transforms the first neuron into $\sigma(t-j-1)$, which is used at the following stage. To ensure that the accumulated quantity remains positive and therefore passes unchanged through the ReLU, define, for $0\leq j\leq K-2$,
\begin{align}\label{eq:partial_sum_def}
  D_j(t)
  :=\gamma_1+m_1t
   +\sum_{i=1}^{j}a_i\sigma(t-i),
\end{align}
where the sum is empty when $j=0$. The functions $D_j$ are used only to describe the partial sums generated by the successive layers. If $0\leq t\leq j$, all the omitted ReLU terms in \eqref{eq:spline} vanish, and hence $ D_j(t)=D(t+1).$ If $j\leq t\leq K-1$, then $D_j$ is affine with slope $ m_1+\sum_{i=1}^{j}a_i=m_{j+1}.$ Since $|D(j+1)|=|\gamma_{j+1}|\leq R$ and $|m_{j+1}|\leq2R$, it follows that
\begin{align}\label{eq:partial_sum}
  |D_j(t)|
  \leq R+2R(K-1)
  \leq2RK,
  \qquad 0\leq t\leq K-1.
\end{align}

Set $C_D:=1+2RK.$ The addition of $C_D$ keeps every accumulated partial sum strictly positive. Define the first ReLU layer $\mathcal D_0:\R\to\R^2$ by
\begin{equation*}
  \mathcal D_0(s)
  :=\vecsigma\bigl(
    s-2,\,
    C_D+\gamma_1+m_1(s-1)
  \bigr)
  =:(v_1,u_0).
\end{equation*}
For $s\in[1,K]$, the first component is $v_1=\sigma(s-2)=\sigma(t-1),$ and \eqref{eq:partial_sum} gives $C_D+D_0(t)\geq1.$ Therefore, the ReLU does not modify the second affine expression, and $u_0=C_D+D_0(t).$ Thus, $\mathcal D_0$ initializes the first ReLU term in \eqref{eq:spline} and the shifted initial partial sum.

For $j=1,\ldots,K-2$, define the ReLU layer
\begin{equation*}
  \mathcal D_j(v,u)
  :=\vecsigma(v-1,u+a_jv)
  =:(v_{j+1},u_j).
\end{equation*}
Suppose $ v_j=\sigma(t-j),$ and $ u_{j-1}=C_D+D_{j-1}(t).$ The first component of $\mathcal D_j(v_j,u_{j-1})$ is
\begin{align*}
  v_{j+1}=\sigma(v_j-1)=\sigma\bigl(\sigma(t-j)-1\bigr)=\sigma(t-j-1).
\end{align*}
The second affine expression is
\begin{align*}
  u_{j-1}+a_jv_j=C_D+D_{j-1}(t)+a_j\sigma(t-j)=C_D+D_j(t).
\end{align*}
By \eqref{eq:partial_sum}, this quantity is at least one. Hence the ReLU leaves the second component unchanged and $u_j=C_D+D_j(t).$ Induction over $j$ therefore yields $v_j=\sigma(t-j),$ and $u_j=C_D+D_j(t).$ After the last hidden layer,
\begin{equation*}
  u_{K-2}
  =C_D+D_{K-2}(t)
  =C_D+D(s),
\end{equation*}
because $D_{K-2}(t)$ contains every term in \eqref{eq:spline}. Define the affine output map
\begin{equation*}
  \mathcal D_{\mathrm{out}}(v,u):=u-C_D.
\end{equation*}
The role of $\mathcal D_{\mathrm{out}}$ is only to remove the positive constant introduced to pass the partial sums through the ReLUs. Consequently,
\begin{align}\label{eq:decoder_final}
  \bigl(
    \mathcal D_{\mathrm{out}}
    \circ\mathcal D_{K-2}
    \circ\cdots\circ
    \mathcal D_1
    \circ\mathcal D_0
  \bigr)(s)
  =D(s),
  \qquad s\in[1,K].
\end{align}
This gives a ReLU realization of $D$ with width two and depth $K$.

When $K=2$, the function $D$ is affine on $[1,2]$ and can be realized there by a width-one ReLU network of depth two. Consequently, for every $K\geq2$, the function $D$ admits a ReLU realization of width at most two and depth at most $K$. Finally,
\begin{equation*}
  |m_j|\leq2R,
  \qquad
  |a_j|\leq4R,
  \qquad
  C_D=1+2RK.
\end{equation*}
Inspecting the weights and biases of $\mathcal D_0$, $\mathcal D_j$, and $\mathcal D_{\mathrm{out}}$ gives
\begin{align}\label{eq:decoder_param}
  \tnorm{(\mathcal W_D,\mathcal B_D)}_\infty
  \leq C(1+RK).
\end{align}

Define the final map by $ \Phi_\eta:=D\circ\phi_\eta.$ The realization of $\phi_\eta$ ends with the affine map extracting its $(d+1)$-st component, while the realization of $D$ begins with an affine map followed by a componentwise ReLU. Composing these two affine maps joins both realizations without increasing the width. Since the realization of $D$ has width at most two and $d+1\geq2$, the resulting network has width $d+1$.

For every $x\in P_{\boldsymbol k}\setminus E_\eta$, $S_r(x_r)=k_r$, and therefore, \eqref{eq:encoder} gives
\begin{equation*}
  \Phi_\eta(x)
  =D(\phi_\eta(x))
  =D(\ell(\boldsymbol k))
  =\gamma_{\ell(\boldsymbol k)}
  =z_{\boldsymbol k}.
\end{equation*}
Moreover, $\phi_\eta(\mathcal C)\subset[1,K]$ and $|D|\leq R$ on $[1,K]$, so $ |\Phi_\eta(x)|\leq R,$ for every $ x\in\mathcal C.$ The depth satisfies
\begin{equation*}
  L_\eta
  \leq L_\phi+K
  \leq3K+d.
\end{equation*}
Combining \eqref{eq:encoder_param} and \eqref{eq:decoder_param} proves \eqref{eq:prop_param_infty}. We estimate the Euclidean norm directly rather than multiplying the largest coefficient by the square root of the total number of parameters. Apart from coefficients bounded in terms of $\mathcal C$ and $d$, the encoder contains two coefficients of magnitude $c_r/\rho_\eta$ for each of the $n_r-1$ interfaces in coordinate $r$. The decoder contributes at most $C(\sqrt K+RK)$ in Euclidean norm. Hence
\[
\tnorm{\WB}_2
\leq C_{\mathcal C,d}
\left[(K+d)^{1/2}+RK+\rho_\eta^{-1}
\left(\sum_{r=1}^d(n_r-1)c_r^2\right)^{1/2}\right].
\]
Using the bound for $\rho_\eta^{-1}$ preceding \eqref{eq:encoder_param} proves \eqref{eq:prop_param_two}.
\end{proof}

\begin{proof}[\textbf{Proof of \Cref{thm:lp}}]\emph{Qualitative approximation.}
Fix an axis-aligned rectangle $\mathcal C\supset\Omega$ and extend $f$ by zero from $\Omega$ to $\mathcal C$, keeping the notation $f$. Then $ \|f\|_{L^p(\mathcal C)}
  =\|f\|_{L^p(\Omega)}.$

Cartesian step functions associated with uniform partitions of $\mathcal C$ are dense in $L^p(\mathcal C)$. Hence there exist an integer $n\geq2$ and values $z_{\boldsymbol k}\in\R$, one for each cell $P_{\boldsymbol k}$ of the uniform partition of $\mathcal C$ into $K=n^d$ cells, for which the function $g(x):=z_{\boldsymbol k},$ for every $x\in\operatorname{int}(P_{\boldsymbol k})$, satisfies
\begin{equation*}
  \|f-g\|_{L^p(\mathcal C)}
  <\frac{\varepsilon}{2}.
\end{equation*}
The values of $g$ on the cell interfaces can be chosen arbitrarily, since their union has Lebesgue measure zero. Now set  
\begin{equation*}
  R:=\max\left\{
    1,\max_{\boldsymbol k\in\mathcal I}|z_{\boldsymbol k}|
  \right\},\qquad\text{and}\qquad
  \eta_\varepsilon
  :=\min\left\{
    \frac{|\mathcal C|}{2},
    \left(\frac{\varepsilon}{4R}\right)^p
  \right\}.
\end{equation*}
Applying Proposition \ref{prop:partition} with the prescribed values $z_{\boldsymbol k}$, the bound $R$, and $\eta=\eta_\varepsilon$ gives a width-$(d+1)$ ReLU network $\Phi_\varepsilon$ and a measurable set $E\subset\mathcal C$ satisfying $|E|<\eta_\varepsilon$ and $|\Phi_\varepsilon|\leq R$ on $\mathcal C$, and $\Phi_\varepsilon(x)=z_{\boldsymbol k}$ for $x\in P_{\boldsymbol k}\setminus E$. Therefore, $\Phi_\varepsilon=g$ almost everywhere on $\mathcal C\setminus E$. Since $|g|\leq R$ almost everywhere on $\mathcal C$,
\begin{equation*}
  \|\Phi_\varepsilon-g\|_{L^p(\mathcal C)}
  =
  \|(\Phi_\varepsilon-g)\mathbf 1_E\|_{L^p(\mathcal C)}
  \leq2R|E|^{1/p}
  <\frac{\varepsilon}{2}.
\end{equation*}
Consequently, we deduce that
\begin{align*}
  \|\Phi_\varepsilon-f\|_{L^p(\Omega)}
  &\leq
  \|\Phi_\varepsilon-g\|_{L^p(\mathcal C)}
  +\|g-f\|_{L^p(\mathcal C)}<\varepsilon,
\end{align*}
which proves \eqref{eq:lp_qualitative}.

\smallskip
\noindent\emph{Approximation of a Sobolev function by cell averages.}
Suppose now that $\Omega$ is a bounded Lipschitz domain and $f\in W^{1,p}(\Omega)$. The quantitative construction replaces $f$ on each cell by its average, applies Proposition \ref{prop:partition} to the resulting values, and estimates separately the error outside and inside the exceptional set.

Let $\mathfrak E:W^{1,p}(\Omega)\to W^{1,p}(\R^d)$ be a bounded extension operator and set $F:=(\mathfrak E f)|_{\mathcal C}.$ Then $F=f$ almost everywhere on $\Omega$ and $\|F\|_{W^{1,p}(\mathcal C)}
  \leq C_{\Omega,d,p}\|f\|_{W^{1,p}(\Omega)}.$ Partition $\mathcal C$ uniformly into $K=n^d$ congruent cells and define
\begin{align}\label{eq:cell_average}
  z_{\boldsymbol k}
  :=\frac{1}{|P_{\boldsymbol k}|}
    \int_{P_{\boldsymbol k}}F(x)\,dx.
\end{align}
Applying the Poincar\'e inequality on each cell and then summing over all cells yields
\begin{align}\label{eq:poincare}
  \sum_{\boldsymbol k}
  \int_{P_{\boldsymbol k}}
  |F-z_{\boldsymbol k}|^p\,dx
  \leq
  C_{\mathcal C,d,p}\,n^{-p}
  \|\nabla F\|_{L^p(\mathcal C)}^p.
\end{align}
Choose the Sobolev exponent
\begin{align}\label{eq:qexp}
  q:=
  \begin{cases}
    dp/(d-p), & p<d,\\
    d/\delta, & p=d>1,\\
    \infty, & p>d\ \text{or}\ d=p=1.
  \end{cases}
\end{align}
For $p=d>1$, the critical Sobolev embedding gives $W^{1,d}(\mathcal C)\hookrightarrow L^{d/\delta}(\mathcal C)$ for the fixed $\delta\in(0,1/2]$, with a constant depending on $\delta$; see \cite[Theorem~4.12, Part~I, Case~B]{adams2003sobolev}. Sobolev embedding and H\"older's inequality on each cell give
\begin{equation}\label{eq:lp_cell_value_bound}
R_n:=\max_{\boldsymbol k}|z_{\boldsymbol k}|
\leq C_{\mathcal C,d,p}n^{d/q}\|F\|_{W^{1,p}(\mathcal C)}.
\end{equation}
Set $\eta_n:=c_{\mathcal C}n^{-(p+dp/q)}$, where $c_{\mathcal C}:=\min\{1,|\mathcal C|/2\}$, and let $g_n:=\sum_{\boldsymbol k}z_{\boldsymbol k}\mathbf 1_{P_{\boldsymbol k}}$. Proposition \ref{prop:partition} gives a network $\Phi_n$ that agrees with $g_n$ outside $E_n$, with $|E_n|<\eta_n$, and both functions are bounded by $R_n$. Therefore,
\[
\|\Phi_n-g_n\|_{L^p(\mathcal C)}
\leq2R_n\eta_n^{1/p}
\leq C_{\mathcal C,d,p}n^{-1}\|F\|_{W^{1,p}(\mathcal C)}.
\]
Combining this estimate with \eqref{eq:poincare} and the extension bound gives
\begin{align}\label{eq:lp_mesh_rate}
  \|\Phi_n-f\|_{L^p(\Omega)}
  \leq
  C_{\Omega,d,p}\,
  n^{-1}\|f\|_{W^{1,p}(\Omega)}.
\end{align}
In the critical case $p=d>1$, the choice $q=d/\delta$ gives $R_n\leq C_{\mathcal C,d,\delta}n^\delta\|F\|_{W^{1,d}(\mathcal C)}$ and $\eta_n=c_{\mathcal C}n^{-d(1+\delta)}$. Consequently, $R_n\eta_n^{1/d}\leq C_{\mathcal C,d,\delta}n^{-1}\|F\|_{W^{1,d}(\mathcal C)}$, so the transition error retains the order $n^{-1}$.

\smallskip
\noindent\emph{Depth and parameter estimates.}
For the uniform partition, consider $K=n^d,$ $n_d=n,$ and
\begin{align}\label{eq:uniform_quantities}
\frac{K}{n_d}=n^{d-1},
\quad
\underline h^{-1}\leq C_{\mathcal C}n,
\quad
\Gamma\leq C_{\mathcal C,d}n,
\quad
\sum_{r=1}^d(n-1)c_r^2
=\frac{n^{2d}-1}{n+1}\leq n^{2d-1}.
\end{align}
Proposition \ref{prop:partition} gives $L_n\leq3n^d+d$. When $p=d>1$, the transition terms in \eqref{eq:prop_param_infty} and \eqref{eq:prop_param_two} are bounded by $Cn^{2d+d\delta}$ and $Cn^{2d+d\delta+1/2}$, respectively. The prescribed-value term satisfies $R_nK\leq C\|F\|_{W^{1,d}(\mathcal C)}n^{d+\delta}$ and is bounded by the same powers. Thus $\kappa_{d,d}=2+\delta$. In all cases, substituting \eqref{eq:lp_cell_value_bound}, $\eta_n^{-1}=c_{\mathcal C}^{-1}n^{p+dp/q}$, and \eqref{eq:uniform_quantities} into the parameter estimates yields
\begin{align}\label{eq:lp_param_mesh}
  \tnorm{\WB}_\infty
  &\leq C_{\Omega,d,p}
  \bigl(1+\|f\|_{W^{1,p}(\Omega)}\bigr)n^{d\kappa_{d,p}},\\
  \tnorm{\WB}_2
  &\leq C_{\Omega,d,p}
  \bigl(1+\|f\|_{W^{1,p}(\Omega)}\bigr)n^{d\kappa_{d,p}+1/2}.
\end{align}

Given an integer $\mathcal L\geq L_0(d)$, define
\begin{align}\label{eq:mesh_from_depth}
  n_{\mathcal L}
  :=
  \left\lfloor
    \left(\frac{\mathcal L-d}{3}\right)^{1/d}
  \right\rfloor,
\end{align}
where $L_0(d)$ is chosen large enough to ensure $n_{\mathcal L}\geq2$. Then $ L_{n_{\mathcal L}}\leq\mathcal L$ and $c_d\mathcal L^{1/d}
  \leq n_{\mathcal L}
  \leq C_d\mathcal L^{1/d}.$ Define $\Phi_{\mathcal L}:=\Phi_{n_{\mathcal L}}.$ Substitution into \eqref{eq:lp_mesh_rate} gives
\begin{equation*}
  \|\Phi_{\mathcal L}-f\|_{L^p(\Omega)}
  \leq
  C_{\Omega,d,p}\,
  \|f\|_{W^{1,p}(\Omega)}
  \mathcal L^{-1/d},
\end{equation*}
which proves \eqref{eq:lp_rate}. Substituting $n=n_{\mathcal L}$ into \eqref{eq:lp_param_mesh} proves \eqref{eq:lp_param}. Choosing $\mathcal L$ proportional to $ 1+
  \|f\|_{W^{1,p}(\Omega)}^d
  \varepsilon^{-d}$ makes the right-hand side of \eqref{eq:lp_rate} smaller than $\varepsilon$ and proves the final complexity statement.
\end{proof}

\begin{proposition}[Near-optimality under coefficient quantization]
\label{prop:encodable}
Let $\Omega\subset\R^d$ be a bounded Lipschitz domain, let $1\leq p<\infty$, and let $\mathcal U$ be the closed unit ball of $W^{1,p}(\Omega)$. Fix $w,\kappa\geq1$. Suppose that, for every $\mathcal L\geq2$, there is a target-independent set $V_{\mathcal L}\subset\R$ with $\#V_{\mathcal L}\leq\mathcal L^\kappa$ such that every $f\in\mathcal U$ can be approximated with error at most $\varepsilon_{\mathcal L}$ in $L^p(\Omega)$ by a ReLU network of width at most $w$ and depth at most $\mathcal L$, all of whose coefficients belong to $V_{\mathcal L}$. Then
\begin{equation}\label{eq:encodable_lower}
\varepsilon_{\mathcal L}
\geq
c_\ast(\mathcal L\log\mathcal L)^{-1/d},
\end{equation}
where $c_\ast>0$ depends only on $\Omega,d,p,w$, and $\kappa$. Conversely, there exist $C,\kappa_0>0$ and $L_0\geq1$ such that, for every $\mathcal L\geq L_0$, one can choose a target-independent set $V_{\mathcal L}\subset\R$ with $\#V_{\mathcal L}\leq\mathcal L^{\kappa_0}$ so that every $f\in\mathcal U$ admits a ReLU network $\Phi_{\mathcal L}$ of width $d+1$ and depth at most $\mathcal L$, with coefficients in $V_{\mathcal L}$, satisfying $\|\Phi_{\mathcal L}-f\|_{L^p(\Omega)}
\leq C\mathcal L^{-1/d},$ together with the parameter bounds in \eqref{eq:lp_param}. Consequently, the rate $\mathcal L^{-1/d}$ is optimal up to a logarithmic factor within this class of networks.
\end{proposition}

\begin{proof}[\textbf{Proof of \Cref{prop:encodable}}]
\emph{Lower bound.}
Fix a closed cube $\mathcal Q_0\subset\Omega$ of side length $\ell_0$ and a nonzero function $\varphi\in C_c^\infty((0,1)^d)$. For $M\geq8$, divide $\mathcal Q_0$ into $M^d$ cubes of side length $h_M:=\ell_0/M$, with lower corners $x_1,\ldots,x_{M^d}$, and define
\[
f_\omega(x):=\lambda_0h_M\sum_{i=1}^{M^d}\omega_i\varphi\left(\frac{x-x_i}{h_M}\right),\qquad \omega\in\{0,1\}^{M^d}.
\]
The scaled functions have disjoint supports. Changing variables on each subcube and using $M^dh_M^d=\ell_0^d$ gives
\[
\|f_\omega\|_{L^p(\Omega)}^p\leq\lambda_0^ph_M^p\ell_0^d\|\varphi\|_{L^p}^p,\qquad \|\nabla f_\omega\|_{L^p(\Omega)}^p\leq\lambda_0^p\ell_0^d\|\nabla\varphi\|_{L^p}^p.
\]
Choose $\lambda_0>0$ sufficiently small that every $f_\omega$ belongs to $\mathcal U$. The same change of variables gives
\[
\|f_\omega-f_{\omega'}\|_{L^p(\Omega)}^p=\lambda_0^ph_M^{p+d}\|\varphi\|_{L^p}^p\operatorname{d_H}(\omega,\omega'),
\]
where $\operatorname{d_H}$ is the Hamming distance.

The Varshamov--Gilbert bound \cite[Section~2.6]{Tsybakov2009} provides a set $\Sigma_M\subset\{0,1\}^{M^d}$ satisfying $\#\Sigma_M\geq2^{M^d/8}$ and $\operatorname{d_H}(\omega,\omega')\geq M^d/8$ for $\omega\neq\omega'$. Hence, for distinct $\omega,\omega'\in\Sigma_M$,
\begin{equation}\label{eq:encodable_packing}
\|f_\omega-f_{\omega'}\|_{L^p(\Omega)}\geq3\lambda_1h_M,\qquad \lambda_1:=\frac{\lambda_0\ell_0^{d/p}\|\varphi\|_{L^p}}{3\cdot8^{1/p}}.
\end{equation}

Fix $\mathcal L\geq2$ and write $\varepsilon:=\varepsilon_{\mathcal L}$. If $\varepsilon\geq\lambda_1\ell_0/8$, then \eqref{eq:encodable_lower} follows after decreasing $c_\ast$. Assume therefore that $\varepsilon<\lambda_1\ell_0/8$ and set $M:=\lfloor\lambda_1\ell_0/\varepsilon\rfloor$. Then $M\geq8$, $h_M\geq\varepsilon/\lambda_1$, and $M\geq\lambda_1\ell_0/(2\varepsilon)$.

For every $\omega\in\Sigma_M$, let $\Phi_\omega$ be an admissible network satisfying $\|\Phi_\omega-f_\omega\|_{L^p(\Omega)}\leq\varepsilon$. For $\omega\neq\omega'$, the triangle inequality and \eqref{eq:encodable_packing} give
\[
\|\Phi_\omega-\Phi_{\omega'}\|_{L^p(\Omega)}\geq3\lambda_1h_M-2\varepsilon\geq\lambda_1h_M>0.
\]
Therefore, at least $\#\Sigma_M$ distinct admissible networks are required.

A network of width at most $w$ and depth at most $\mathcal L$ has at most $C_{d,w}\mathcal L$ coefficients. There are at most $\mathcal Lw^{\mathcal L}$ possible choices of depth and hidden-layer widths. For each fixed architecture, the coefficient restriction $\#V_{\mathcal L}\leq\mathcal L^\kappa$ permits at most $(\mathcal L^\kappa)^{C_{d,w}\mathcal L}$ parameter assignments. Hence the total number of admissible networks is at most
\[
\mathcal Lw^{\mathcal L}(\mathcal L^\kappa)^{C_{d,w}\mathcal L}\leq\mathcal L^{C'\mathcal L}
\]
for some $C'=C'(d,w,\kappa)$. Since $\#\Sigma_M\geq2^{M^d/8}$, we obtain $2^{M^d/8}\leq\mathcal L^{C'\mathcal L}$ and therefore
\[
M^d\leq\frac{8C'}{\log2}\mathcal L\log\mathcal L.
\]
Combining this inequality with $M\geq\lambda_1\ell_0/(2\varepsilon)$ proves \eqref{eq:encodable_lower}.

\smallskip
\noindent\emph{Encodable realization.}
Use the construction from the proof of \Cref{thm:lp}, choosing the surrounding rectangle $\mathcal C=\prod_{r=1}^d[a_r,b_r]$ with rational vertices. Let $Q_{\mathcal C}\in\N$ be a common denominator of all $a_r$ and $H_r=b_r-a_r$, and let $q$ be defined in \eqref{eq:qexp}. When $p=d>1$, the constants and coefficient sets in this construction may also depend on the fixed choice of $\delta$.

For $f\in\mathcal U$, let $F$ be the extension used in the proof of \Cref{thm:lp}, and let $z_{\boldsymbol k}$ be its cell averages. The extension estimate and \eqref{eq:lp_cell_value_bound} give $R_n:=\max_{\boldsymbol k}|z_{\boldsymbol k}|\leq C_0n^{d/q}$, where $C_0=C_0(\Omega,d,p)$ is independent of $f$. Define the integer $B_n:=\lceil C_0n^{d/q}\rceil+2$ and replace every cell average $z_{\boldsymbol k}$ by a nearest point $\widetilde z_{\boldsymbol k}\in n^{-1}\Z$. Then
\[
|\widetilde z_{\boldsymbol k}-z_{\boldsymbol k}|\leq\frac{1}{2n},\qquad |\widetilde z_{\boldsymbol k}|\leq B_n.
\]
If $g_n$ and $\widetilde g_n$ denote the step functions with values $z_{\boldsymbol k}$ and $\widetilde z_{\boldsymbol k}$, respectively, then
\[
\|\widetilde g_n-g_n\|_{L^p(\mathcal C)}\leq\frac{|\mathcal C|^{1/p}}{2n}.
\]

Let $\rho_{\eta_n}$ be the transition width used in the proof of \Cref{thm:lp}, and choose $\nu\in\mathbb Z$ such that $\rho_{\eta_n}/2<2^{-\nu}\leq\rho_{\eta_n}$. Replacing $\rho_{\eta_n}$ by $\widetilde\rho_n:=2^{-\nu}$ preserves the exceptional-set estimate and gives $\widetilde\rho_n^{-1}<2\rho_{\eta_n}^{-1}$.

Apply Proposition~\ref{prop:partition} to the labels $\widetilde z_{\boldsymbol k}$ with bound $B_n$ and transition width $\widetilde\rho_n$. The resulting network $\widetilde\Phi_n$ agrees with $\widetilde g_n$ outside a set $E_n$ satisfying $|E_n|<\eta_n$. Since $B_n\leq C_{\Omega,d,p}n^{d/q}$ and $\eta_n=c_{\mathcal C}n^{-(p+dp/q)}$,
\[
\|\widetilde\Phi_n-\widetilde g_n\|_{L^p(\mathcal C)}\leq2B_n|E_n|^{1/p}\leq C_{\Omega,d,p}n^{-1}.
\]
Together with \eqref{eq:poincare} and the quantization error, the triangle inequality gives $\|\widetilde\Phi_n-F\|_{L^p(\mathcal C)}\leq C_{\Omega,d,p}n^{-1}$. Taking $n=n_{\mathcal L}$ from \eqref{eq:mesh_from_depth} proves $\|\Phi_{\mathcal L}-f\|_{L^p(\Omega)}\leq C\mathcal L^{-1/d}$. The bounds $B_n\leq Cn^{d/q}$ and $\widetilde\rho_n^{-1}<2\rho_{\eta_n}^{-1}$ also preserve \eqref{eq:lp_param_mesh}, and hence give the parameter estimates in \eqref{eq:lp_param}.

We finish by defining a target-independent set containing every coefficient. The uniform partition satisfies $t_{r,j}-a_r=jH_r/n$. The explicit formulas for $\mathcal T_0$, $\mathcal A_{r,0}$, $\mathcal A_r$, and $\mathcal B_{r,j}$ in the proof of Proposition~\ref{prop:partition} show that every geometric coefficient belongs to
\[
V_n^{\mathrm{geo}}:=\{0,\pm1\}\cup\{\pm c_r2^\nu:1\leq r\leq d\}\cup\left[(Q_{\mathcal C}n2^\nu)^{-1}\Z\cap[-M_{\mathcal C},M_{\mathcal C}]\right],
\]
where $M_{\mathcal C}$ depends only on $\mathcal C$. From the definitions of $\rho_{\eta_n}$ and $\eta_n$,
\[
2^\nu<2\rho_{\eta_n}^{-1}\leq C_{\mathcal C,d,p}n^{1+p+dp/q}.
\]
It follows that $\#V_n^{\mathrm{geo}}\leq C_{\mathcal C,d,p}n^{2+p+dp/q}$. The quantized labels, the decoder slopes, and their successive differences all belong to $n^{-1}\Z$. Using the target-independent bound $B_n$ in the decoder gives $C_D=1+2B_nK\in\N$. Therefore every decoder coefficient belongs to $V_n^{\mathrm{dec}}:=n^{-1}\Z\cap[-5B_nK,5B_nK]$. Since $K=n^d$ and $B_n\leq Cn^{d/q}$, we have
\[
\#V_n^{\mathrm{dec}}\leq1+10nB_nK\leq C_{\Omega,d,p}n^{1+d+d/q}.
\]

Set $V_{\mathcal L}:=V_{n_{\mathcal L}}^{\mathrm{geo}}\cup V_{n_{\mathcal L}}^{\mathrm{dec}}$. The set $V_{\mathcal L}$ depends on $\mathcal L,\Omega,d,p$ and, when $p=d>1$, on $\delta$, but is independent of $f$. Since $n_{\mathcal L}\leq C_d\mathcal L^{1/d}$, the two cardinality estimates give $\#V_{\mathcal L}\leq\mathcal L^{\kappa_0}$ for some $\kappa_0=\kappa_0(\Omega,d,p)$ and every sufficiently large $\mathcal L$. Increasing $L_0$ if necessary proves the encodable realization.
\end{proof}

\begin{proof}[\textbf{Proof of Corollary \ref{cor:vector}}]
We first record the vector-valued version of the cellwise construction in Proposition \ref{prop:partition}. If $K=1$, the required map is constant, so assume $K\geq2$. By Steps 1 and 2 of the proof of Proposition \ref{prop:partition}, for every $\eta\in(0,|\mathcal C|)$ there are a set $E_\eta\subset\mathcal C$ and a scalar-valued network computing $\phi_\eta$ such that $|E_\eta|<\eta$, $\phi_\eta(\mathcal C)\subset[1,K]$, and $\phi_\eta(x)=\ell(\boldsymbol k)$ for $x\in P_{\boldsymbol k}\setminus E_\eta$. This network has width $d+1$ and satisfies \eqref{eq:encoder_param} and \eqref{eq:encoder_depth}.

Let $z_{\boldsymbol k}\in\R^m$ satisfy $\max_{\boldsymbol k}|z_{\boldsymbol k}|_2\leq R$, and set $\gamma_j:=z_{\ell^{-1}(j)}$. Let $D:[1,K]\to\R^m$ be the continuous piecewise-affine interpolant determined by $D(j)=\gamma_j$. Since each $D(s)$ is a convex combination of two consecutive labels, $|D(s)|_2\leq R$ on $[1,K]$.

We next adapt the decoder from Step 3 of the proof of Proposition \ref{prop:partition}. For $K\geq3$, put $t=s-1$, $M_j:=\gamma_{j+1}-\gamma_j$, and $A_j:=M_{j+1}-M_j$. Then
$D(s)=\gamma_1+M_1t+\sum_{j=1}^{K-2}A_j\sigma(t-j).$
Define $P_j(t):=\gamma_1+M_1t+\sum_{i=1}^jA_i\sigma(t-i)$. The argument proving \eqref{eq:partial_sum}, applied with the Euclidean norm, gives $|P_j(t)|_2\leq2RK$ for $t\in[0,K-1]$. Hence, with $C_D:=1+2RK$ and $\mathbf 1_m:=(1,\ldots,1)$, define
\begin{align*}
\mathcal D_0(s)&:=\vecsigma\bigl(s-2,C_D\mathbf 1_m+\gamma_1+M_1(s-1)\bigr),\\
\mathcal D_j(v,u)&:=\vecsigma\bigl(v-1,u+A_jv\bigr),\qquad 1\leq j\leq K-2.
\end{align*}
The induction used in \eqref{eq:decoder_final} applies componentwise and shows that after the $j$-th update the state is $(\sigma(t-j-1),C_D\mathbf 1_m+P_j(t))$. Therefore the affine output map $(v,u)\mapsto u-C_D\mathbf 1_m$ produces $D(s)$. This gives a network computing $D$ with width $m+1$, depth $K$, and parameter bound $C_m(1+RK)$. For $K=2$, the affine interpolant is computed directly by a network of width $m+1$ and depth $2$, with the same bound.

Set $\Psi_\eta:=D\circ\phi_\eta$. To describe the composition precisely, recall that the network computing $\phi_\eta$ ends with the coordinate projection $\pi(y)=y_{d+1}$, whereas the first hidden layer of the decoder has the form $s\mapsto\vecsigma(As+b)$. Replace these two consecutive affine maps by $y\mapsto A\pi(y)+b$. This produces a valid transition from a hidden layer of dimension $d+1$ to one of dimension $m+1$; the definition of a network allows consecutive hidden layers to have different dimensions, so no additional embedding is required. Since $\pi$ is a coordinate projection, this composition does not enlarge the preceding parameter bounds. Consequently, $\Psi_\eta$ has width $\max\{d+1,m+1\}$ and depth at most $3K+d$, satisfies $\Psi_\eta(x)=z_{\boldsymbol k}$ on $P_{\boldsymbol k}\setminus E_\eta$, and obeys $|\Psi_\eta(x)|_2\leq R$ on $\mathcal C$. The analogues of \eqref{eq:prop_param_infty} and \eqref{eq:prop_param_two} follow from \eqref{eq:encoder_param}, the decoder bound above, and the fact that the constants may now depend on $m$.

For the qualitative assertion, extend $f$ by zero from $\Omega$ to $\mathcal C$ and choose a Cartesian step function $g=\sum_{\boldsymbol k}z_{\boldsymbol k}\mathbf 1_{P_{\boldsymbol k}}$ such that $\|g-f\|_{L^p(\mathcal C;\R^m)}<\varepsilon/2$. Set $R:=\max\{1,\max_{\boldsymbol k}|z_{\boldsymbol k}|_2\}$ and choose $\eta<\min\{|\mathcal C|,(\varepsilon/(4R))^p\}$. The vector-valued cellwise construction gives a network $\Phi_\varepsilon$ agreeing with $g$ on $\mathcal C\setminus E_\eta$ and bounded by $R$ on $\mathcal C$; hence 
\[\|\Phi_\varepsilon-g\|_{L^p(\mathcal C;\R^m)}\leq2R|E_\eta|^{1/p}<\varepsilon/2.
\]
Therefore $\|\Phi_\varepsilon-f\|_{L^p(\Omega;\R^m)}<\varepsilon$.

For the quantitative assertion, apply the scalar argument in the proof of \Cref{thm:lp} componentwise to a bounded Sobolev extension of $f$, with $q$ as in \eqref{eq:qexp}. The cellwise Poincar\'e estimate, the $L^q$ bound for the cell averages, and the choice $\eta_n=c_{\mathcal C}n^{-(p+dp/q)}$ remain valid with constants depending on $m$. Applying the vector-valued cellwise construction then gives $\|\Phi_n-f\|_{L^p(\Omega;\R^m)}\leq C_{\Omega,d,m,p}n^{-1}\|f\|_{W^{1,p}(\Omega;\R^m)}$. The vector analogues of \eqref{eq:prop_param_infty} and \eqref{eq:prop_param_two}, followed by \eqref{eq:uniform_quantities}, give \eqref{eq:lp_param_mesh} with the same exponents. Choosing $n=n_{\mathcal L}$ proves \eqref{eq:vector_rate} and the stated parameter bounds.
\end{proof}

Before proving \Cref{thm:negative_sobolev_approximation} we record the averaging estimate on which it
rests. Throughout, $\Pi_n$ denotes the cell-averaging operator associated with the uniform partition of the axis-aligned rectangle $\mathcal C$ into $n^d$ congruent cells:
\begin{equation}\label{eq:cell_averaging_operator}
\Pi_nF
:=
\sum_{\boldsymbol k}F_{P_{\boldsymbol k}}\mathbf 1_{P_{\boldsymbol k}},
\qquad
F_P
:=
\frac{1}{|P|}\int_PF(x)\,dx.
\end{equation}

\begin{lemma}[Cell averages in negative Sobolev norms]
\label{lem:cell_averages_negative_sobolev}
Let $1<p<\infty$, $0<s\leq1$, and $m\geq1$. For every $F\in L^p(\mathcal C;\R^m)$,
\begin{equation}\label{eq:cell_average_negative_lp}
\|F-\Pi_nF\|_{W^{-s,p}(\mathcal C;\R^m)}
\leq
C_{\mathcal C,d,m,p,s}\,n^{-s}
\|F\|_{L^p(\mathcal C;\R^m)}.
\end{equation}
If $F\in W^{1,p}(\mathcal C;\R^m)$, then
\begin{equation}\label{eq:cell_average_negative_w1p}
\|F-\Pi_nF\|_{W^{-s,p}(\mathcal C;\R^m)}
\leq
C_{\mathcal C,d,m,p,s}\,n^{-(1+s)}
\|F\|_{W^{1,p}(\mathcal C;\R^m)}.
\end{equation}
\end{lemma}

\begin{proof}
Set $h:=\text{diam}(P)\asymp n^{-1}$. By cellwise cancellation,
\[
 \langle F-\Pi_nF,\psi\rangle
 =\sum_P\int_P(F-F_P)\cdot(\psi-\psi_P)\,dx .
\]
The scaled Poincar\'e--Wirtinger inequality on cubes, in its fractional form
for $0<s<1$ \cite[Chapter~17]{leoni2017}
(see also \cite[Lemma~3.8]{goffi2021}) and in its classical form for $s=1$,
gives
\[
 \Bigl(\sum_P\|\psi-\psi_P\|_{L^{p'}(P)}^{p'}\Bigr)^{1/p'}
 \le Ch^s|\psi|_{W^{s,p'}(\mathcal C)}.
\]
Consequently, by H\"older's inequality,
\[
 |\langle F-\Pi_nF,\psi\rangle|
 \le Ch^s
 \Bigl(\sum_P\|F-F_P\|_{L^p(P)}^p\Bigr)^{1/p}
 |\psi|_{W^{s,p'}(\mathcal C)}.
\]
Finally,
\[
 \Bigl(\sum_P\|F-F_P\|_{L^p(P)}^p\Bigr)^{1/p}
 \le
 \begin{cases}
  2\|F\|_{L^p(\mathcal C)},&F\in L^p(\mathcal C),\\
  Ch\|\nabla F\|_{L^p(\mathcal C)},&F\in W^{1,p}(\mathcal C),
 \end{cases}
\]
where the second estimate is the classical Poincar\'e--Wirtinger
inequality. Taking the supremum over the unit ball of
$W_0^{s,p'}(\mathcal C)$ proves both assertions.
\end{proof}

\begin{proof}[\textbf{Proof of \Cref{thm:negative_sobolev_approximation}}]
Fix an axis-aligned rectangle $\mathcal C$ such that $\overline\Omega\subset\mathcal C$. We first compare the negative Sobolev norms on $\Omega$ and $\mathcal C$. Let $u\in L^p(\mathcal C;\R^m)$ and let $\psi\in W_0^{s,p'}(\Omega;\R^m)$. The zero extension $\widetilde\psi$ restricted to $\mathcal C$ belongs to $W_0^{s,p'}(\mathcal C;\R^m)$, and its zero extension from $\mathcal C$ to $\R^d$ is again $\widetilde\psi$. Consequently, $\|\widetilde\psi|_{\mathcal C}\|_{W_0^{s,p'}(\mathcal C;\R^m)}
=
\|\psi\|_{W_0^{s,p'}(\Omega;\R^m)}$ and $\int_\Omega u|_\Omega\cdot\psi\,dx
=
\int_\mathcal C u\cdot\widetilde\psi\,dx$. Taking the supremum over the test functions in \eqref{eq:negative_norm_definition} gives
\begin{equation}\label{eq:negative_norm_restriction}
\|u|_\Omega\|_{W^{-s,p}(\Omega;\R^m)}
\leq
\|u\|_{W^{-s,p}(\mathcal C;\R^m)}.
\end{equation}
It therefore suffices to construct the approximating networks on $\mathcal C$.

We use the following estimate in both parts. The Sobolev embedding $W_0^{s,p'}(\mathcal C)\hookrightarrow L^{q^*_{d,p,s}}(\mathcal C)$ and H\"older's inequality show that, whenever $g$ is supported in a measurable set $E\subset\mathcal C$ and $\|g\|_{L^\infty}\leq B$,
\begin{equation}\label{eq:negative_small_support}
\|g\|_{W^{-s,p}(\mathcal C;\R^m)}
\leq C_{\mathcal C,d,m,p,s}B|E|^{\beta_{d,p,s}}.
\end{equation}

\smallskip
\noindent\emph{Part \textup{(i)}.}
Extend $f$ by zero from $\Omega$ to a function $F\in L^p(\mathcal C;\R^m)$. Then
\begin{equation}\label{eq:zero_extension_lp_norm}
\|F\|_{L^p(\mathcal C;\R^m)}
=
\|f\|_{L^p(\Omega;\R^m)}.
\end{equation}
Partition $\mathcal C$ uniformly into $K=n^d$ cells and define $z_{\boldsymbol k}:=F_{P_{\boldsymbol k}}.$
Because $|P_{\boldsymbol k}|=|\mathcal C|n^{-d}$, H\"older's inequality gives
\begin{align}
R_n
:=
\max_{\boldsymbol k}\|z_{\boldsymbol k}\|_2
&\leq
\max_{\boldsymbol k}|P_{\boldsymbol k}|^{-1/p}
\|F\|_{L^p(P_{\boldsymbol k};\R^m)}\leq
C_{\mathcal C,p}\,n^{d/p}
\|F\|_{L^p(\mathcal C;\R^m)}.
\label{eq:negative_cell_value_bound}
\end{align}
Set
\begin{equation}\label{eq:negative_lp_exceptional_measure}
\eta_n
:=
  c_{\mathcal C}n^{-\lambda_0},
\qquad
c_{\mathcal C}
:=
\min\left\{1,\frac{|\mathcal C|}{2}\right\}.
\end{equation}
Apply the vector-valued extension of Proposition \ref{prop:partition}, established in the proof of Corollary \ref{cor:vector}, to the labels $z_{\boldsymbol k}$ with $R=R_n$ and $\eta=\eta_n$. Denote the resulting network by $\Phi_n$ and its exceptional set by $E_n$. The functions $\Phi_n$ and $\Pi_nF$ agree outside $E_n$ and are bounded there by $R_n$. Hence \eqref{eq:negative_small_support}, \eqref{eq:negative_cell_value_bound}, and the definition of $\lambda_0$ give
\begin{equation}\label{eq:negative_lp_network_to_average}
\|\Phi_n-\Pi_nF\|_{W^{-s,p}(\mathcal C;\R^m)}
\leq C R_n\eta_n^{\beta_{d,p,s}}
\leq C n^{-s}\|F\|_{L^p(\mathcal C;\R^m)}.
\end{equation}
Combining this estimate with \eqref{eq:cell_average_negative_lp}, we obtain
\begin{align}
\|\Phi_n-F\|_{W^{-s,p}(\mathcal C;\R^m)}
&\leq
\|\Phi_n-\Pi_nF\|_{W^{-s,p}(\mathcal C;\R^m)}
+\|\Pi_nF-F\|_{W^{-s,p}(\mathcal C;\R^m)}\\&\leq
C_{\mathcal C,d,m,p,s}\,n^{-s}
\|F\|_{L^p(\mathcal C;\R^m)}.
\label{eq:negative_lp_mesh_rate}
\end{align}
The restriction estimate \eqref{eq:negative_norm_restriction} and \eqref{eq:zero_extension_lp_norm} give the same bound for $\Phi_n-f$ on $\Omega$.

For the parameters, substitute \eqref{eq:negative_cell_value_bound}, \eqref{eq:negative_lp_exceptional_measure}, and \eqref{eq:uniform_quantities} into the vector analogues of \eqref{eq:prop_param_infty} and \eqref{eq:prop_param_two}. Since $\lambda_0>d/p$, this gives
\begin{align}\label{eq:negative_lp_parameter_mesh}
\tnorm{\WB}_\infty
&\leq C_{\mathcal C,d,m,p,s}
\bigl(1+\|F\|_{L^p}\bigr)n^{d+\lambda_0},\\
\tnorm{\WB}_2
&\leq C_{\mathcal C,d,m,p,s}
\bigl(1+\|F\|_{L^p}\bigr)n^{d+\lambda_0+1/2}.
\end{align}
For $\mathcal L\geq L_0(d)$, choose $n=n_{\mathcal L}$ as in \eqref{eq:mesh_from_depth}, increasing $L_0(d)$ if necessary so that $n_{\mathcal L}\geq2$. The resulting network has depth at most $\mathcal L$, and $c_d\mathcal L^{1/d}
\leq
n_{\mathcal L}
\leq
C_d\mathcal L^{1/d}.$ Substituting $n=n_{\mathcal L}$ into \eqref{eq:negative_lp_mesh_rate} and \eqref{eq:negative_lp_parameter_mesh} proves \eqref{eq:negative_lp_rate}--\eqref{eq:negative_lp_parameters_two}.

\smallskip
\noindent\emph{Part \textup{(ii)}.}
Let $F\in W^{1,p}(\mathcal C;\R^m)$ be the restriction to $\mathcal C$ of a bounded Sobolev extension of $f$. Then
\begin{equation}\label{eq:negative_sobolev_extension_bound}
F=f\quad\text{a.e. on }\Omega,
\qquad
\|F\|_{W^{1,p}(\mathcal C;\R^m)}
\leq
C_{\Omega,d,m,p}
\|f\|_{W^{1,p}(\Omega;\R^m)}.
\end{equation}
Use the same uniform partition, set $z_{\boldsymbol k}:=F_{P_{\boldsymbol k}}$, and let $R_n:=\max_{\boldsymbol k}\|z_{\boldsymbol k}\|_2$. With $q_{d,p}$ from \eqref{eq:negative_support_exponents}, Sobolev embedding and H\"older's inequality give
\begin{equation}\label{eq:negative_w1p_cell_value_bound}
R_n\leq C_{\mathcal C,d,m,p}n^{d/q_{d,p}}
\|F\|_{W^{1,p}(\mathcal C;\R^m)}.
\end{equation}
Set
\begin{equation}\label{eq:negative_w1p_exceptional_measure}
\eta_n:=c_{\mathcal C}n^{-\lambda_1}.
\end{equation}
Apply the vector-valued cellwise construction with these labels and $\eta_n$, and denote the resulting network and exceptional set by $\widetilde\Phi_n$ and $\widetilde E_n$. By \eqref{eq:negative_small_support}, \eqref{eq:negative_w1p_cell_value_bound}, and the definition of $\lambda_1$,
\begin{equation}\label{eq:negative_w1p_network_to_average}
\|\widetilde\Phi_n-\Pi_nF\|_{W^{-s,p}(\mathcal C;\R^m)}
\leq C R_n\eta_n^{\beta_{d,p,s}}
\leq Cn^{-(1+s)}\|F\|_{W^{1,p}(\mathcal C;\R^m)}.
\end{equation}
Together with \eqref{eq:cell_average_negative_w1p}, this yields
\begin{equation}\label{eq:negative_w1p_mesh_rate}
\|\widetilde\Phi_n-F\|_{W^{-s,p}(\mathcal C;\R^m)}
\leq C_{\mathcal C,d,m,p,s}n^{-(1+s)}
\|F\|_{W^{1,p}(\mathcal C;\R^m)}.
\end{equation}
Equations \eqref{eq:negative_norm_restriction} and \eqref{eq:negative_sobolev_extension_bound} give the corresponding estimate on $\Omega$.

Finally, substituting \eqref{eq:negative_w1p_cell_value_bound}, \eqref{eq:negative_w1p_exceptional_measure}, and \eqref{eq:uniform_quantities} into the vector analogues of \eqref{eq:prop_param_infty} and \eqref{eq:prop_param_two} gives
\begin{align}\label{eq:negative_w1p_parameter_mesh}
\tnorm{\WB}_\infty
&\leq C_{\mathcal C,d,m,p,s}
\bigl(1+\|F\|_{W^{1,p}}\bigr)n^{d+\lambda_1},\\
\tnorm{\WB}_2
&\leq C_{\mathcal C,d,m,p,s}
\bigl(1+\|F\|_{W^{1,p}}\bigr)n^{d+\lambda_1+1/2}.
\end{align}
Choosing $n=n_{\mathcal L}$ and using \eqref{eq:negative_sobolev_extension_bound} proves \eqref{eq:negative_w1p_rate}, \eqref{eq:negative_w1p_parameters}, and \eqref{eq:negative_w1p_parameters_two}.
\end{proof}

\begin{proof}[\textbf{Proof of \Cref{thm:histogram}}] 
We first estimate the error of the piecewise-constant histogram and then the
additional error introduced when it is represented by a continuous ReLU
network.

\smallskip
\noindent\emph{Step 1: risk of the empirical histogram.}
Consider the histogram $H_{N,n}$ introduced in \Cref{rem:histogram}. Fix an arbitrary cell index $\boldsymbol k$ and set $p_{\boldsymbol k}:=\mu(P_{\boldsymbol k})$. Since the partition is uniform, every cell has Euclidean diameter at most
$C_{\mathcal C,d}n^{-1}$. On the event
$\{N_{\boldsymbol k}\geq1\}$, for every $x\in P_{\boldsymbol k}$,
H\"older continuity and the triangle inequality give
\begin{align}\label{eq:hist_nonempty}
  \|Z_{\boldsymbol k}-f(x)\|_2
  \leq
  \frac{1}{N_{\boldsymbol k}}
  \sum_{i:X_i\in P_{\boldsymbol k}}
  \|f(X_i)-f(x)\|_2 \leq
  A\bigl(C_{\mathcal C,d}n^{-1}\bigr)^\alpha
  \leq C_{\mathcal C,d}A n^{-\alpha}.
\end{align}
On the event $\{N_{\boldsymbol k}=0\}$, the definition
$Z_{\boldsymbol k}=0$ instead gives
\begin{equation*}
  \|Z_{\boldsymbol k}-f(x)\|_2
  =\|f(x)\|_2
  \leq R.
\end{equation*}

The random variable $N_{\boldsymbol k}$ has the binomial distribution with
parameters $N$ and $p_{\boldsymbol k}$. In particular, $ \mathbb P(N_{\boldsymbol k}=0)
  =(1-p_{\boldsymbol k})^N.$ Splitting according to whether the cell is empty and using
\eqref{eq:hist_nonempty}, we obtain, for every
$x\in P_{\boldsymbol k}$,
\begin{equation*}
  \mathbb E\bigl[\|Z_{\boldsymbol k}-f(x)\|_2^2\bigr]
  \leq
  C_{\mathcal C,d}A^2n^{-2\alpha}
  +R^2(1-p_{\boldsymbol k})^N.
\end{equation*}
Tonelli's theorem therefore yields
\begin{align}\label{eq:hist_empirical}
  \mathbb E\!\left[
    \|H_{N,n}-f\|_{L^2(\mu;\R^m)}^2
  \right]
  &\leq
  C_{\mathcal C,d}A^2n^{-2\alpha}
  \sum_{\boldsymbol k}p_{\boldsymbol k}
  +R^2\sum_{\boldsymbol k}
  p_{\boldsymbol k}(1-p_{\boldsymbol k})^N \leq
  C_{\mathcal C,d}A^2n^{-2\alpha}
  +\frac{R^2n^d}{N+1}.
\end{align}
Here we used $\sum_{\boldsymbol k}p_{\boldsymbol k}=1$, the fact that there are $n^d$ cells, and the elementary estimate $\sup_{0\leq u\leq1}u(1-u)^N=N^N/(N+1)^{N+1}\leq1/(N+1)$.

\smallskip
\noindent\emph{Step 2: network representation of the empirical histogram.} Fix the observed sample and set $\widehat R:=\max_{\boldsymbol k}\|Z_{\boldsymbol k}\|_2$. By the definition of the empirical cell values, $\widehat R\leq R$. Apply the vector-valued extension of Proposition \ref{prop:partition}, established in the proof of Corollary \ref{cor:vector}, to the labels $Z_{\boldsymbol k}$ with bound $\widehat R$ and exceptional measure $\eta$. It gives a measurable set $E_\eta\subset\mathcal C$, with $|E_\eta|<\eta$, and a network $\widehat\Phi_{N,n,\eta}$ such that $\widehat\Phi_{N,n,\eta}=H_{N,n}$ on $\mathcal C\setminus E_\eta$ and $\|\widehat\Phi_{N,n,\eta}(x)\|_2\leq\widehat R\leq R$ for every $x\in\mathcal C$. Here $E_\eta$ and the geometric part of the network depend only on the partition and $\eta$, while the remaining parameters
are measurable functions of the empirical cell values. Since every
$Z_{\boldsymbol k}$ is a measurable function of the observations,
$\widehat\Phi_{N,n,\eta}$ is a measurable estimator.

Because $\widehat\Phi_{N,n,\eta}$ agrees with $H_{N,n}$ outside
$E_\eta$, while both $\widehat\Phi_{N,n,\eta}$ and $f$ have Euclidean norm
at most $R$ on $\mathcal C$, we have
\begin{align}\label{eq:hist_decomp}
  \|\widehat\Phi_{N,n,\eta}-f\|_{L^2(\mu;\R^m)}^2
  &\leq
  \|H_{N,n}-f\|_{L^2(\mu;\R^m)}^2
  +4R^2\mu(E_\eta)\leq
  \|H_{N,n}-f\|_{L^2(\mu;\R^m)}^2
  +4R^2\overline q\,\eta.
\end{align}
Here we used $\mu(E_\eta)=\int_{E_\eta}q_\mu(x)\,dx\leq\overline q\,|E_\eta|<\overline q\,\eta$. Taking expectations in \eqref{eq:hist_decomp} and invoking
\eqref{eq:hist_empirical} proves \eqref{eq:hist_risk}.

For completeness, we also record how the parameter estimates specialize to the present uniform partition. The construction has width at most $\max\{d+1,m+1\}$ and depth at most $3n^d+d$. Substituting the uniform-grid relations \eqref{eq:uniform_quantities} into the vector-valued parameter estimate established in the proof of Corollary \ref{cor:vector} yields
\begin{align}\label{eq:parameter_estim_histo}
  \tnorm{\WB}_\infty
  &\leq C_{\mathcal C,d,m}
  \left[
    1+Rn^d
    +n^{d-1}\bigl(n+n\eta^{-1}\bigr)
  \right] \leq C_{\mathcal C,d,m}
  \left[
    1+(1+R)n^d+n^d\eta^{-1}
  \right].
\end{align}
The vector analogue of \eqref{eq:prop_param_two} and \eqref{eq:uniform_quantities} give
\[
\tnorm{\WB}_2
\leq C_{\mathcal C,d,m}
\left[n^{d/2}+Rn^d+n^{d+1/2}(1+\eta^{-1})\right].
\]

\smallskip
\noindent\emph{Step 3: choice of scales.}
Let $n_N$ and $\eta_N$ be as in \eqref{eq:hist_scales}. Notice first that
$0<\eta_N<|\mathcal C|$. Since $N\geq1$, the definition of $n_N$ implies $N^{1/(2\alpha+d)}
  \leq n_N
  \leq 2N^{1/(2\alpha+d)}.$ Consequently,
\begin{align}\label{eq:hist_balance}
  n_N^{-2\alpha}
  &\leq N^{-2\alpha/(2\alpha+d)},
  &
  \frac{n_N^d}{N+1}
  &\leq C_{d,\alpha}N^{-2\alpha/(2\alpha+d)},
  &
  \eta_N
  &\leq C_{\mathcal C}N^{-2\alpha/(2\alpha+d)}.
\end{align}
Inserting these three estimates into \eqref{eq:hist_risk} proves
\eqref{eq:hist_rate}. Finally, $n_N^d\leq C_{d,\alpha}N^{d/(2\alpha+d)}$ gives the asserted depth bound, whereas
\begin{equation*}
  n_N^d\eta_N^{-1}
  =c_{\mathcal C}^{-1}n_N^{d+2\alpha}
  \leq C_{\mathcal C,d,\alpha}N
\end{equation*}
and the parameter estimate \eqref{eq:parameter_estim_histo} give \eqref{eq:param_norm_theorem_histo}. The refined Euclidean estimate above and $n_N^{d+1/2}\eta_N^{-1}\leq C N^{1+1/[2(2\alpha+d)]}$ prove \eqref{eq:param_norm_two_theorem_histo}.
\end{proof}

\begin{proof}[\textbf{Proof of Corollary \ref{cor:histogram_uniform}}]
Write $n:=n_{N,c}$, $K:=K_{N,c}$, and $\eta:=\eta_{N,c}$. There is $N_0=N_0(d,c)\geq3$ such that $(N/(c\log N))^{1/d}\geq2$ for every $N\geq N_0$. For such $N$,
\begin{equation}\label{eq:K_two_sided}
2^{-d}\,\frac{N}{c\log N}\leq K\leq\frac{N}{c\log N}.
\end{equation}
Since $q_\mu\geq\underline q$, every cell satisfies $p_{\boldsymbol k}=\mu(P_{\boldsymbol k})\geq\underline q\,|P_{\boldsymbol k}|=\underline q\,|\mathcal C|/K$. Hence, by \eqref{eq:K_two_sided}, $c\,\underline q\,|\mathcal C|>2\alpha/d$, and $\log N\geq1$,
\[
\sum_{\boldsymbol k}p_{\boldsymbol k}(1-p_{\boldsymbol k})^N
\leq\max_{\boldsymbol k}(1-p_{\boldsymbol k})^N
\leq e^{-\underline q|\mathcal C|N/K}
\leq N^{-c\,\underline q|\mathcal C|}
\leq N^{-2\alpha/d}
\leq\left(\frac{\log N}{N}\right)^{2\alpha/d}.
\]
Moreover, \eqref{eq:K_two_sided} gives $n^{-2\alpha}\leq2^{2\alpha}(c\log N/N)^{2\alpha/d}$, and hence $\eta\leq C_{\mathcal C,d,\alpha,c}(\log N/N)^{2\alpha/d}$. Inserting these bounds into the intermediate inequality in \eqref{eq:hist_empirical}, which together with $\sum_{\boldsymbol k}p_{\boldsymbol k}=1$ reads
\[
\mathbb E\!\left[\|H_{N,n}-f\|_{L^2(\mu;\R^m)}^2\right]
\leq C_{\mathcal C,d}A^2n^{-2\alpha}
+R^2\sum_{\boldsymbol k}p_{\boldsymbol k}(1-p_{\boldsymbol k})^N,
\]
and then into \eqref{eq:hist_decomp} proves the risk bound for $N\geq N_0$. For $3\leq N<N_0$, the risk is at most $4R^2$, and $(\log N/N)^{2\alpha/d}$ is bounded below by a constant depending only on $d$, $\alpha$, and $c$; the bound follows after enlarging the constant.

The construction has depth at most $3K+d$, which is $O_{d,c}(N/\log N)$. Since $\eta^{-1}=c_{\mathcal C}^{-1}K^{2\alpha/d}$, the bounds follow from \eqref{eq:parameter_estim_histo} and its refined Euclidean counterpart in Step~2.
\end{proof}

\bibliographystyle{abbrv}
\bibliography{refs_last}

\end{document}